\documentclass[11pt]{article}

\usepackage[letterpaper,margin=1in]{geometry}
\usepackage[T1]{fontenc}
\usepackage{lmodern}
\usepackage{amsmath,amssymb}
\usepackage{graphicx}
\usepackage{array}
\usepackage{booktabs}
\usepackage{caption}
\usepackage{url}
\usepackage[colorlinks=true,allcolors=blue]{hyperref}

\newcommand{\tabnote}[1]{\par\vspace{2pt}{\footnotesize #1\par}}

\makeatletter
\renewcommand{\@biblabel}[1]{#1.}
\makeatother

\title{Information density of multimodal evidence across transportation tasks}
\author{}
\date{}

\begin{document}

\begin{center}
{\LARGE\bfseries Information density of multimodal evidence across
transportation tasks\par}
\vspace{1.1em}
{\large
Zhen~Zhou$^{1,4,\dagger}$, Shaoweihua~Liu$^{1,\dagger}$, Yunyang~Shi$^{2,\dagger}$,
Liuzheng~Li$^{3}$, Xuhao~Da$^{2}$, Haowei~Wang$^{2}$, Jianfei~Cai$^{4}$,
Zhiyuan~Liu$^{1,3,\ast}$\par}
\vspace{7pt}
{\small
$^{1}$Jiangsu Key Laboratory of Urban ITS, Jiangsu Province Collaborative Innovation
Center of Modern Urban Traffic Technologies, School of Transportation, Southeast
University, Nanjing, China\par
\vspace{1pt}
$^{2}$School of Artificial Intelligence and Computer Science, Jiangnan University,
Wuxi, China\par
\vspace{1pt}
$^{3}$School of Statistics and Data Science, Southeast University, Nanjing, China\par
\vspace{1pt}
$^{4}$Department of Data Science and Artificial Intelligence, Monash University,
Clayton, Victoria, Australia\par}
\vspace{5pt}
{\small$^{\ast}$Corresponding author: zhiyuanl@seu.edu.cn \quad
$^{\dagger}$These authors contributed equally.\par}
\end{center}

\vspace{6pt}

\begin{abstract}
More sensory evidence does not necessarily improve the decisions of multimodal
systems. Measuring evidence quality must therefore weigh what evidence changes
against what it costs to represent. Here we formalize this distinction as
model-relative effective information density, the ratio of discriminative gain to
evidence code length. Across 13 transportation tasks, five modalities and three
open-weight models, density differences arose primarily from representation cost,
not information gain. Density did not predict individual outputs; instead, it
marked an upper envelope of attainable performance, driven by between-task
variation, and remained strongly rank-correlated across occlusion ratios. The
density map distinguished four regimes of evidence use, explaining why similar
inputs yield different outcomes. Region-level density also guided cross-attention
towards evidence-efficient regions, yielding significant improvements in
image-classification performance. At the task level, density further informed
exploratory fixed routing across heterogeneous predictors. Density thus links
evidence quality to attainable performance and informs its allocation.
\end{abstract}

Multimodal systems can receive abundant visual or sensor evidence yet still fail
on counting, spatial relations and other basic tasks \cite{SchulzeBuschoff2025,TongEyesWideShut2024},
and they become less reliable even as they grow larger and more instructable
\cite{ZhouLarger2024}. The bottleneck is not the amount of evidence but what a
model extracts from it per unit of representation cost. Multimodal models are
meanwhile being unified under a single next-token-prediction objective
\cite{WangNextToken2026}, deployed efficiently on edge devices
\cite{YaoGPT4VEdge2025}, and applied across remote sensing
\cite{WuRemoteSensing2025}, bioimage analysis \cite{ZhangBioimage2024}, medical
image interpretation \cite{JinHiddenFlaws2024,MaChestXray2025}, cardiac health
assessment \cite{GuCardiac2026} and genomics \cite{deAlmeidaDNA2025}. Existing
explanations emphasize redundancy, supervision, bandwidth or representation
convergence \cite{EktefaieGraphs2023,RadfordCLIP2021,OrhanLake2024}, but these
accounts do not share a common quantity with which evidence from different
modalities can be compared.

Information-theoretic work offers the pieces of such a comparison. Model-based
compression has been linked to downstream performance
\cite{LiCompression2025,Deletang2024}, the representations of trained networks
have been explained through a balance of compression and expansion
\cite{Farrell2022}, masked-modelling objectives have shown that much of the raw
signal is redundant and can be largely removed during pre-training
\cite{HeMAE2022,TongVideoMAE2022}, and token-level analyses have informed visual
token pruning \cite{ChenHalfTokens2024}. These studies nevertheless tend to
isolate one modality, model family or task. A cross-modal test requires both a
measure of decision-relevant gain and a measure of the representation required to
deliver that gain.

\begin{figure}[htbp]
\centering
\centering
\includegraphics[width=0.9\textwidth]{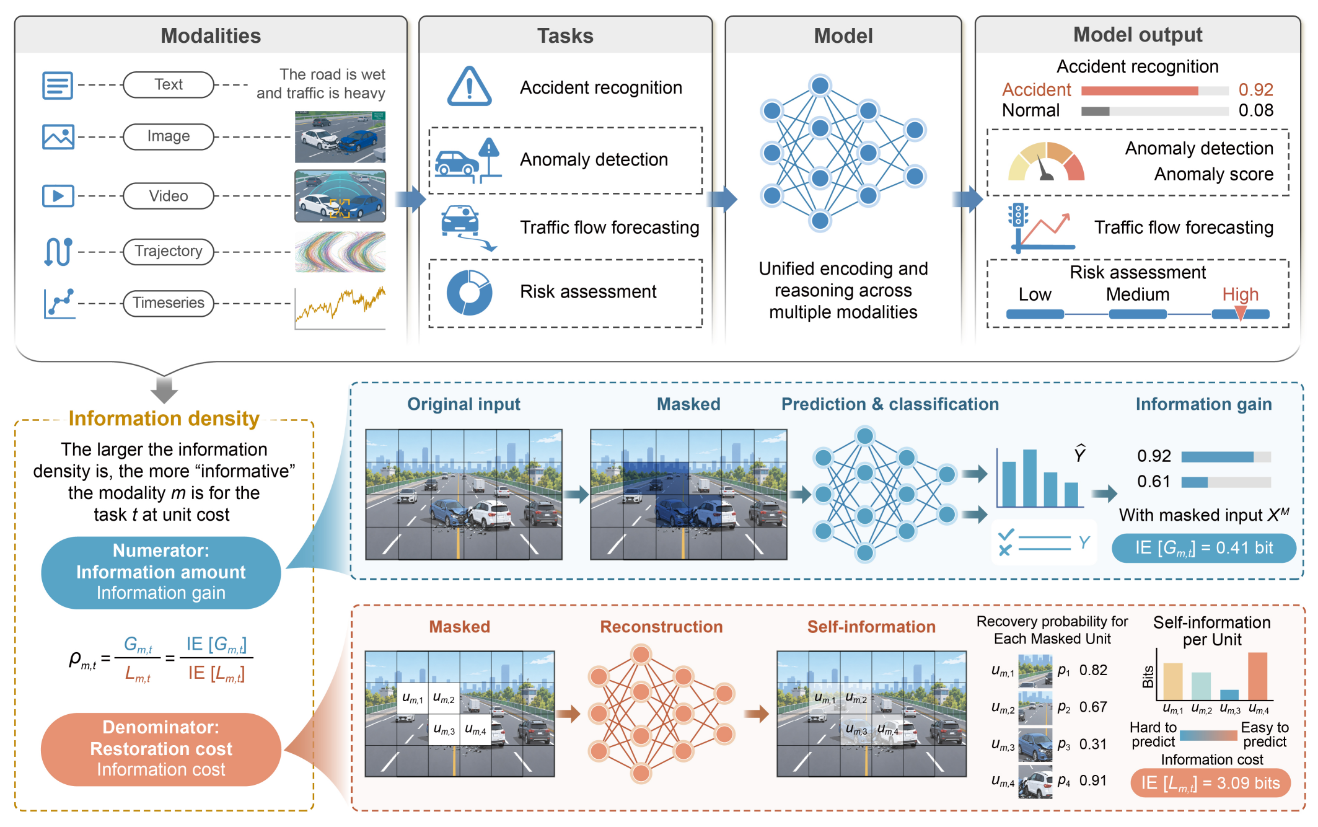}
\caption{\textbf{Measuring model-relative effective information density.}
(\textbf{A}) A single transportation task is paired with five evidence
representations --- text, image, LiDAR, trajectory and structured records --- so
that heterogeneous modalities are compared on the same decision scale.
(\textbf{B}) Discriminative gain $G$. Each evidence unit is revealed under
a frozen occlusion protocol, and $G$ is the resulting change in log probability
assigned to the correct candidate answer; $G>0$ indicates supportive evidence,
$G<0$ indicates misleading evidence. (\textbf{C}) Representation cost $L$.
The same unit is scored by a modality-appropriate encoding model, and $L$ is the
code length, in bits, required to represent it; a compact text report carries a
small $L$, whereas image tokens carry a large $L$. (\textbf{D}) Effective
information density, defined as $\rho=G/L$, the useful decision gain obtained per
unit representation cost. Dense evidence combines large gain with modest cost;
sparse evidence adds cost without gain; evidence with $G<0$ actively interferes
with the decision. Aggregation over units and scenarios yields the
task--modality density estimates used throughout the study.}
\label{fig:density}
\end{figure}

Transportation provides a controlled setting because the same operational problem
can be described through text, images, LiDAR, trajectories and structured records.
We assembled 13 measured tasks spanning accident recognition, anomaly detection,
flow forecasting and risk assessment. For each available task--modality--model
condition, the analysis estimates the change in log evidence for the correct
answer and the code length of the revealed evidence under a frozen occlusion
protocol. The relevant question is narrower than whether a modality is
informative in the abstract: how much decision-relevant evidence does a model
extract per unit cost of representing that evidence? Effective information density
is defined as the ratio between discriminative gain and evidence code length
(Fig.~\ref{fig:density}). The quantity is explicitly model-relative and
task-conditional, consistent with the general principle that no single learner is
optimal across all problems \cite{WolpertNoFreeLunch1997}. It measures usable
evidence, rather than an intrinsic property of text, images, LiDAR, trajectories
or structured records.

The empirical claim is correspondingly specific. Information density is not
expected to explain the mean accuracy of heterogeneous models, for which
architecture, training data and domain priors may dominate individual outcomes
\cite{Halevy2009}. The test is instead whether density constrains what is
achievable: as density increases, the upper performance envelope should rise.
This formulation treats apparent exceptions as diagnostic cases, including
low-density but high-accuracy domain models, high-density inputs that are not yet
exploited and negative-density evidence that interferes with a decision.

We evaluated this account in a traffic-oriented multimodal benchmark containing 13
tasks and five modality classes. The analysis separates the origin of density
differences from their consequence for performance: Fig.~\ref{fig:origin} shows
how gain and representation cost create the measured density landscape, whereas
Fig.~\ref{fig:frontier} tests whether that landscape organizes the attainable
performance frontier. The same quantity is also tested constructively: density
estimated at the region level is used to bias cross-attention fusion towards
evidence-efficient regions (Fig.~\ref{fig:attention}). At a complementary task
level, an exploratory case study examines how information density can assist task
routing across heterogeneous predictors, using an incident chain to assign
semantic extraction and structured temporal prediction to different readers within
one pipeline. Full measurement, robustness and task-protocol details are provided
in the Appendix.

\section{Experimental setting and analysis logic}

The benchmark spans accident recognition, anomaly detection, traffic-flow
forecasting and risk-related tasks, assembled from four data sources: six
incident-analysis tasks from the G25 traffic-incident records (crash-type
classification, preliminary incident-severity assessment, lane-occupancy
identification, incident-impact assessment, short-term flow prediction under
incident conditions and incident-duration prediction); four driving-scene
question-answering tasks from NuScenes-QA \cite{QianNuScenesQA2024} (object
detection, motion-state recognition, object counting and existence judgement); one
origin--destination estimation task from the Taoyuan Expressway, Taiwan; and two
crash-analysis tasks from the Zhejiang Expressway, China (crash-type
classification and involved-vehicle count estimation). Each task is expressed
through two or three of the five evidence classes, and three open-weight reference
models (Qwen3-VL-8B \cite{BaiQwen3VL2025}, Mistral NeMo \cite{MistralNeMo2024} and
Gemma-3-12B-IT \cite{Gemma3_2025}) provide complementary estimates of usable
evidence. Density is estimated at four occlusion ratios (5\%, 10\%, 20\% and
30\%), the scenario is the independent sampling unit, and each measured
task--modality--model combination constitutes one cell. In total, the dataset
contains 43 measured cells and 172 density estimates, with each cell evaluated at
all four occlusion levels (table A1). The analysis first resolves the
sources of density variation and then examines its relationship with performance;
full statistical results are reported in Supplementary Text.

\section{Representation cost drives density differences}

\begin{figure}[htbp]
\centering
\centering
\includegraphics[width=0.9\textwidth]{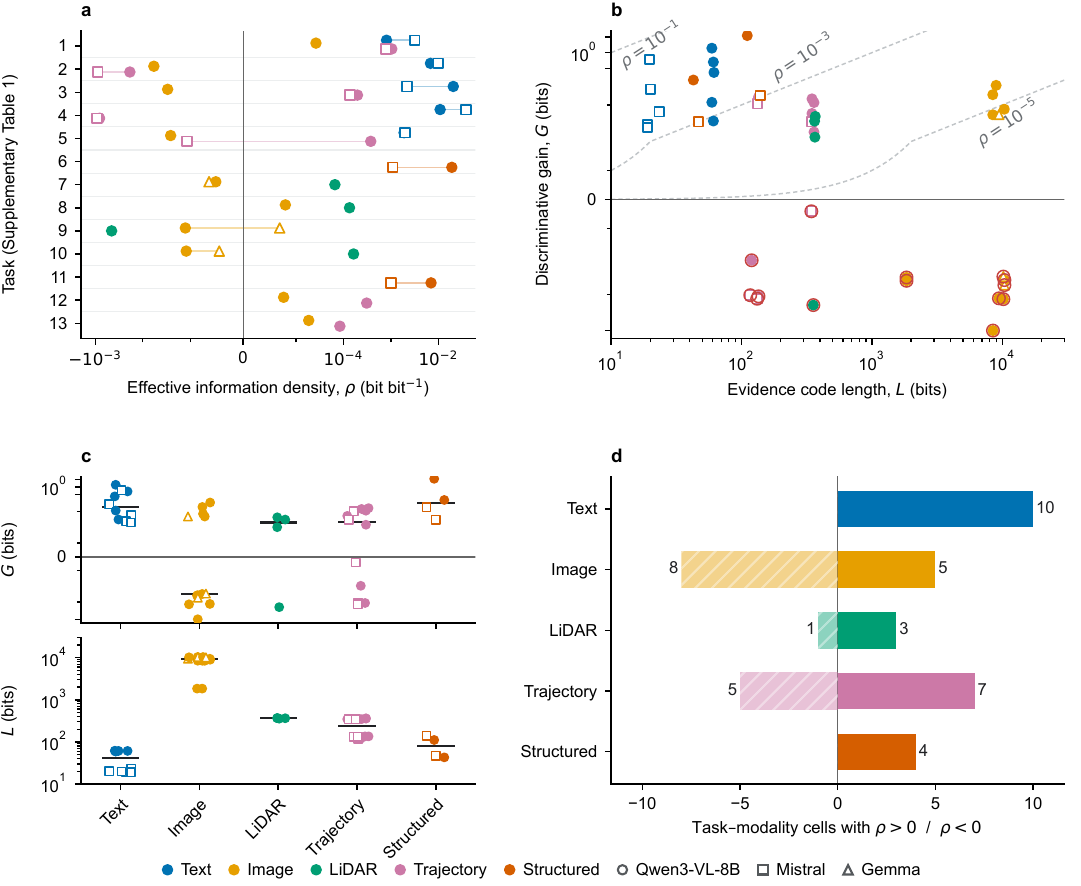}
\caption{\textbf{Origin of effective information density.}
(\textbf{A}) Measured task--modality density landscape at 5\% occlusion.
Rows are the 13 measured tasks, numbered as in table A1; each point is
one task--modality--model observation of $\rho$ on a sign-preserving logarithmic
axis, and short horizontal lines connect models measured within the same
task--modality cell. (\textbf{B}) Gain--cost decomposition. Discriminative
gain $G$ is plotted against evidence code length $L$ (both in bits); dashed guides
are iso-density lines of constant $\rho=G/L$, so that movement upwards (more
support for the correct answer) or leftwards (cheaper representation) increases
density. Red circles mark observations with negative gain, for which the revealed
evidence reduces the probability of the correct answer and cheaper representation
cannot help. (\textbf{C}) Marginal distributions of $G$ (top) and $L$
(bottom) by modality; horizontal bars are medians. Gain distributions overlap
substantially across modalities, whereas code-length distributions are clearly
displaced, identifying representation cost --- not gain --- as the dominant source
of cross-modality density differences in this benchmark. (\textbf{D}) Signed density outcomes per modality at 5\% occlusion: counts of task--modality
cells with positive (solid) and negative (hatched) $\rho$, showing that supportive
and interfering regimes coexist within the same modality classes. Throughout,
colour denotes modality and marker shape denotes the reference model (circles,
Qwen3-VL-8B; squares, Mistral NeMo; triangles, Gemma).}
\label{fig:origin}
\end{figure}

Across the measured task--modality landscape, effective information density varied
widely, both within individual task families and within individual modality
classes (Fig.~\ref{fig:origin}A). A modality that is efficient for one
decision is therefore not necessarily efficient for another: its value depends on
whether the encoded evidence changes the model's belief about the answer and on
how much representation is required to deliver that change. The resulting matrix
is not an intrinsic ranking of text, images, LiDAR, trajectories or structured
records, but a map of task- and model-conditional evidence efficiency.

The gain--cost decomposition identifies the source of this heterogeneity
(Fig.~\ref{fig:origin}B). Evidence units can produce similar changes in
the model's belief while occupying different efficiency regimes, because their
code lengths differ. Compact evidence is not necessarily useful when it adds
little decision-relevant information; and observations with negative gain form a
distinct interference regime, in which revealing the evidence reduces the
probability assigned to the correct answer.

The modality-level distributions clarify which component accounts for most of the
observed separation: representation cost, rather than gain, is the dominant source
of cross-modality density differences in this benchmark
(Fig.~\ref{fig:origin}C). A high-bandwidth input is therefore not
automatically more informative because it contains more raw detail; what matters
is the task-relevant belief change retained per unit of encoded evidence. The
comparison does not imply that shorter representations are always preferable,
because low cost without positive gain remains uninformative; it identifies
compression and task-aligned representation as levers for improving density.

Supportive and interfering regimes coexist within the same modality classes
(Fig.~\ref{fig:origin}D). Negative-density observations are not simply
poor measurements: they mark evidence that moves the model away from the correct
answer, which may arise from misleading context, imperfect alignment or
representation artifacts. Near-zero density instead suggests redundancy, weak task
alignment or evidence units too coarse to isolate the useful signal. The
decomposition therefore indicates whether improvement should target evidence
selection, encoding cost or the model's use of the evidence. Because 57 of 172
gain intervals include zero (table A5), the sign of a substantial
minority of density estimates is not statistically resolved; the counts in
Fig.~\ref{fig:origin}D are point-estimate classifications.

The density landscape therefore cannot be reduced to modality bandwidth or
prediction accuracy. In the present measurements, representational cost provides
much of the separation among modalities, while the sign and magnitude of gain
determine whether that representation is useful.

\section{Density bounds attainable performance}

\begin{figure}[htbp]
\centering
\centering
\includegraphics[width=0.9\textwidth]{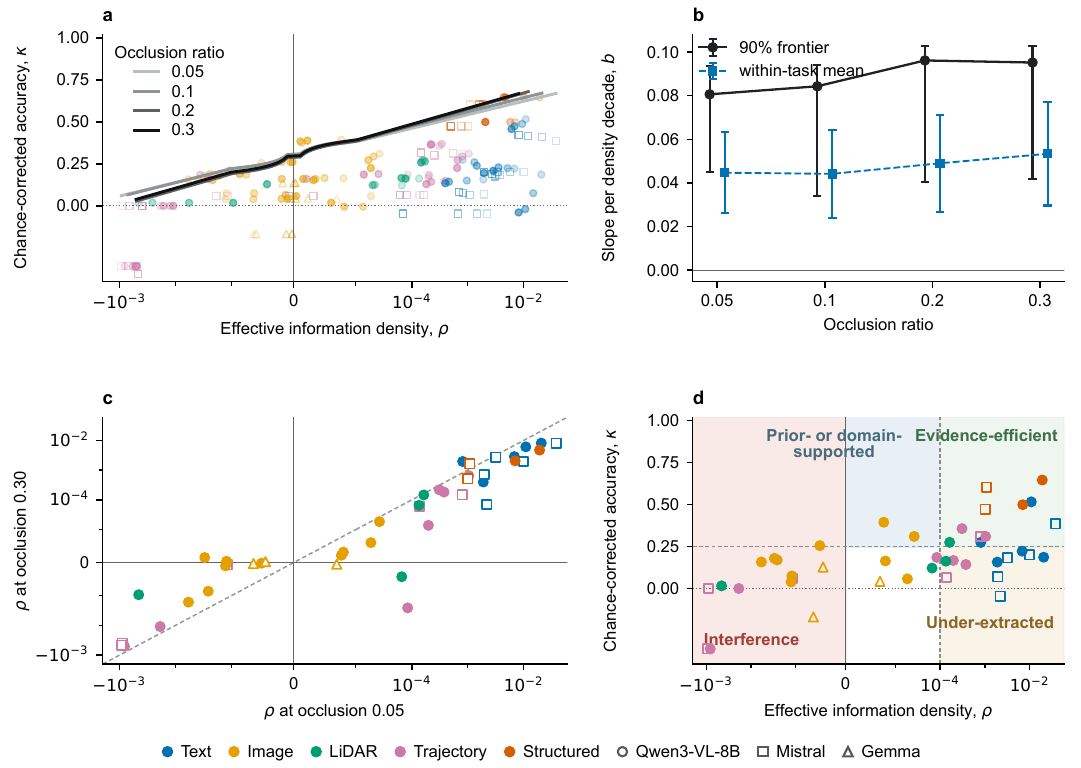}
\caption{\textbf{Effective information density and attainable performance.}
(\textbf{A}) Upper-performance frontiers. Chance-corrected accuracy
$\kappa$ is plotted against effective information density $\rho$ for four occlusion
ratios (0.05--0.30, labelled at the line ends). Lines are $\tau=0.90$
upper-quantile regressions fitted on the signed-log density axis; frontier slopes
are positive at every occlusion level ($+$8.1, $+$8.4, $+$9.6 and $+$9.5
percentage points per density decade at 0.05, 0.10, 0.20 and 0.30 occlusion,
respectively). Observations below the frontier are retained: they are systems that
possessed the evidence opportunity but did not fully convert it into performance.
(\textbf{B}) Frontier effect versus mean effect. The upper-frontier slope
(circles) is compared with the within-task mean slope (squares), the latter fitted
after removing task-specific performance levels; error bars are 95\% bootstrap
intervals from cluster-level resampling (1,000 resamples). The frontier slope stays
positive across occlusion levels and is about twice the within-task mean slope,
indicating that density marks an attainable-performance envelope whose dominant
component lies between tasks. (\textbf{C}) Stability of the density
ranking. $\rho$ at 30\% occlusion versus $\rho$ at 5\% occlusion for the 43 cells
measured at both levels; the dashed line is the identity. Rankings remain strongly
correlated under substantially stronger masking (Spearman $r=0.940$,
$P=8.7\times10^{-21}$), and 86.0\% of observations retain their density sign;
disagreements concentrate near $\rho=0$, where small changes in gain can flip the
sign. (\textbf{D}) Diagnostic regions in the density--performance plane.
The shaded quadrants are defined by the plotted reference thresholds
($\rho=10^{-4}$, $\kappa=0.25$): evidence-efficient (high density, high
performance), under-extracted (high density, low performance --- evidence is
available but unused), prior- or domain-supported (low density, high performance
--- performance rests on priors rather than the measured input) and
interference-dominated (negative density).}
\label{fig:frontier}
\end{figure}

The measured density landscape constrained the upper level of performance that
models attained. Because models with the same evidence efficiency can differ in
architecture, training exposure and optimization, the account concerns the
performance envelope rather than the conditional mean. Upper-quantile regression
gave a positive frontier at every tested occlusion level, with slopes of $+$8.1,
$+$8.4, $+$9.6 and $+$9.5 percentage points per density decade at 5\%, 10\%, 20\%
and 30\% occlusion (Fig.~\ref{fig:frontier}A). Higher-density evidence
was thus associated with a higher attainable level of chance-corrected
performance. Observations below the frontier represent systems that possessed a
given evidence opportunity but did not fully convert it into task performance.
Density specifies the quality of the available evidence relative to its
representation cost; it does not guarantee that every model will exploit that
resource equally well. Although the matrix contains only 13 task clusters, a
task-level cluster bootstrap gives 95\% intervals that exclude zero at every
occlusion level, and cell-level resampling excludes it as well (Appendix,
Table~A6). The slope is stable to the choice of quantile ($\tau=0.80$--0.95,
giving 5.7 to 9.6 percentage points) and to removing any single task (13 of 13
positive).

A fixed-effects ladder locates the frontier between tasks. Adding task intercepts
reduces the density slope from 8.1 to 0.5 percentage points per decade
($P=0.13$; table A7), so the upper envelope is carried primarily by
between-task variation: tasks whose evidence is denser also reach higher accuracy.
The within-task mean association is nevertheless positive at every occlusion level
($+$4.4 to $+$5.3 percentage points per decade;
Fig.~\ref{fig:frontier}B), and with task and modality intercepts the
quantile slope remains positive ($+$3.6 percentage points, $P<0.001$). This
within-task component is concentrated rather than uniform --- excluding the
incident-impact-assessment task reduces the within-task mean slope to $+$0.6 to
$+$1.4 percentage points --- so the frontier is read as chiefly a cross-task
ordering, and the within-task slope is not used as independent evidence against a
task-difficulty account.

The ordering of evidence efficiency was not specific to mild masking. Density
estimates at 5\% and 30\% occlusion remained strongly rank-correlated (Spearman
$r=0.940$, $P=8.7\times10^{-21}$; $n=43$), and 86.0\% of observations retained the
same density sign (Fig.~\ref{fig:frontier}C). Rank agreement indicates
that observations identified as relatively efficient under light occlusion
generally remained so when substantially more evidence was removed. Sign agreement
adds a different test: whether evidence remained supportive or interfering, rather
than merely preserving its relative position. Disagreements were concentrated near
zero, where small changes in gain can reverse the sign; these boundary cases are
better treated as uncertain or weak-evidence regimes than as stable positive or
negative examples.

The joint density--performance plane turns this relationship into a diagnostic map
(Fig.~\ref{fig:frontier}D). High-density but low-performing systems
receive potentially useful evidence yet fail to exploit it, pointing to
limitations in fusion, reasoning, calibration or downstream optimization rather
than to a shortage of information; they are candidates for model-side improvement,
because the evidence resource is already present. Low density combined with low
performance indicates that the measured evidence is weak, costly or actively
interfering, so progress requires better evidence acquisition, segmentation or
representation. Low density combined with high performance identifies a different
regime: specialized or domain models may perform well through prior knowledge,
training exposure or inductive bias even when the measured evidence contributes
little per unit cost. This region separates competence already stored in the model
from performance supported by the measured input, and it cautions against
inferring from raw accuracy alone that a modality is informative.

The four panels therefore support a bounded reading of information density as an
evidence constraint. Density does not determine every observed score, but it marks
the upper range of performance that the available evidence can support. The stable
ordering across occlusion levels, and across reference models (overall
$\rho=0.79$ over 48 matched Qwen3-VL-8B--Mistral NeMo observations, driven by
trajectories, $\rho=0.87$, and structured records, $\rho=0.52$; text rankings agree
substantially less, $\rho=0.25$; table A4), is consistent with an
evidence constraint; but because the frontier is carried by between-task
variation, task difficulty cannot be excluded as a co-determinant. Deviations
below the frontier are thus diagnostically useful: they reveal where model
capability, prior knowledge or evidence interference modifies the conversion of
information into performance.

\section{Density-guided cross-attention}

The density map is diagnostic, but the same quantity can also be used
constructively. We therefore asked whether density estimated inside a multimodal
model could steer fusion towards evidence that is decision-relevant yet cheap to
represent. In the fusion architecture, a visual encoder partitions each image into
regions \cite{Anderson2018}, and lightweight probe heads estimate two distributions
over the candidate answers for every region: a question-only posterior $p_{b}$
obtained from the task prompt alone and a region posterior $p_{i}$ obtained after
observing the region. Region density is defined as the Kullback--Leibler divergence
between these distributions divided by the region's token budget. The divergence is
the region's expected log-probability gain about the answer, a region-level analogue
of discriminative gain, and the token budget plays the role of evidence code length,
so this quantity is an in-model estimate of effective information density. Region
density then enters cross-attention \cite{Vaswani2017,LiAlignBeforeFuse2021} as an
additive logit bias that increases monotonically with density; at zero bias strength
the layer reduces exactly to standard cross-attention, so any improvement can be
attributed to the density signal rather than to additional capacity.

The mechanism was evaluated on five image-classification benchmarks with candidate
sets ranging from $K=10$ to $K=102$ classes (CIFAR-10 \cite{Krizhevsky2009},
CIFAR-100 \cite{Krizhevsky2009}, Flowers102 \cite{Nilsback2008}, OxfordPets
\cite{Parkhi2012} and DTD \cite{Cimpoi2014}) and three visual encoders (CLIP
ViT-L/14 \cite{RadfordCLIP2021}, SigLIP2 Base \cite{TschannenSigLIP2_2025} and a
combined DINOv3 \cite{SimeoniDINOv3_2025}--CLIP encoder), with three random seeds
per dataset--encoder pair. For each pair, the bias strength $\gamma$ was selected on
a validation split from a frozen grid (0, 0.03, 0.1, 0.3, 1, 3 and 10), where
$\gamma=0$ recovers vanilla cross-attention and serves as the paired baseline. Test
performance was measured as balanced accuracy; every dataset--encoder--seed
condition was run both with and without the density bias, so all comparisons are
paired.

\begin{figure}[htbp]
\centering
\centering
\includegraphics[width=0.9\textwidth]{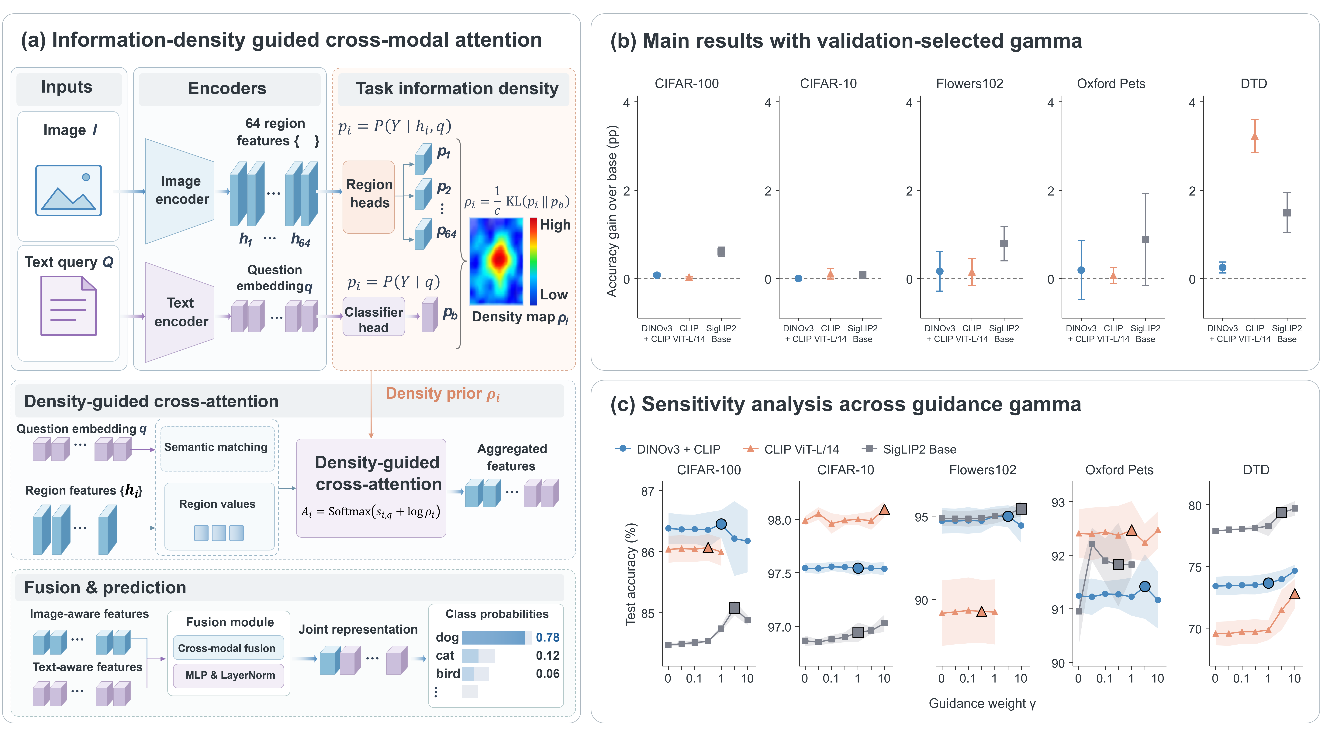}
\caption{\textbf{Density-guided cross-attention reweights image regions by task
information density.} (\textbf{A}) Each image is split into 64 regions, and
a region head predicts a class posterior for every region; a classifier head applied
to the question alone gives a question-only posterior. The divergence between the
two measures how far a region moves the decision, and this density enters
cross-attention as a prior on the matching score, so regions that shift the decision
away from the question-only prior receive more weight. (\textbf{B}) Gain in
mean per-class accuracy over the unguided model at the validation-selected guidance
strength, averaged over three random seeds (bars, s.d.). Gain is negligible where
accuracy is already high (CIFAR-10, at most 0.11 percentage points) and largest
where the visual evidence is weakest (DTD, 3.23 points for CLIP ViT-L/14).
(\textbf{C}) Test accuracy against guidance strength on a pre-specified
grid, where zero means no guidance; bands are s.d. and ringed markers the setting
chosen on validation. Sensitivity is modest except for DTD. Blue, visual pathway;
coral, language pathway; gold, information density.}
\label{fig:attention}
\end{figure}

Density-guided attention improved balanced accuracy in 38 of 45 paired runs
(84.4\%), with a mean gain of $+$0.54 percentage points over the $\gamma=0$ baseline
(two-sided Wilcoxon signed-rank test, $P=2.1\times10^{-6}$;
Fig.~\ref{fig:attention}B). The gains were largest where baseline
performance left headroom: on DTD, the most difficult benchmark, density guidance
added $+$3.23 points for CLIP ViT-L/14 and $+$1.49 points for SigLIP2 Base, whereas
on CIFAR-10, where baseline accuracy exceeds 97\%, the change was negligible
($+$0.06 points on average). Test accuracy varied across the pre-specified guidance
grid (Fig.~\ref{fig:attention}C), and validation-based selection chose
dataset-dependent intermediate values ($\gamma=0.3$--10). Because $\gamma=0$ is
nested within the same architecture, these gains are attributable to the density
bias itself rather than to additional model capacity.

\section{Density-informed task routing}

We compared All-ML, All-LLM and fixed ID-Routing on 332 PeMS incident scenarios
with chronological training, validation and test partitions (Table~\ref{tab:routing}).
The fixed ID-Routing allocation was informed by the task-level density estimates in
Fig.~\ref{fig:origin}A. This exploratory analysis evaluates a fixed
allocation, not a trained online router.

On the 50 test scenarios, ID-Routing and All-LLM achieved the same Macro-F1 for T1
(0.7070) and T2 (0.8148), exceeding All-ML (0.6227 and 0.5617, respectively).
Validation was less consistent: ID-Routing improved T2 Macro-F1 (0.8813 versus
0.6977 for All-ML) but remained lower for T1 (0.6301 versus 0.6760). The
classification pattern therefore does not generalize uniformly across splits. For
T3, test MAE was similar for ID-Routing and All-ML (36.678 versus 36.506 min) and
higher for All-LLM (39.400 min). For the primary six-step overall T4 endpoint,
ID-Routing had the lowest point estimate (41.335 vehicles per 5 min per horizon),
compared with 41.852 for All-ML and 43.117 for All-LLM, and it gave the lowest MAE
at five of the six forecast horizons. However, validation T4 MAE did not favor
ID-Routing over All-ML (43.253 versus 43.204), and both paired
scenario-bootstrap 95\% intervals for the test differences included zero: $-1.94$ to
0.44 against All-ML and $-5.17$ to 1.95 against All-LLM. The results therefore
support the feasibility of information-density-assisted task routing, but not a
general performance advantage.

\begin{table}[htbp]
\centering
\centering
\caption{\textbf{Test-set performance in the illustrative information-density-assisted
task-routing case study.} T1 and T2 are incident-type and observable injury-status
classification; T3 is incident-duration regression; T4 is six-step traffic-flow
forecasting (T1 $\parallel$ T2 $\rightarrow$ T3 $\rightarrow$ T4). All-ML uses
machine-learning predictors throughout, All-LLM uses DeepSeek-V4.1-Flash throughout,
and ID-Routing uses LLM $\rightarrow$ LLM $\rightarrow$ ML $\rightarrow$ ML.
T1/T2 use Macro-F1 (higher is better); T3 and $+$30 min T4 use MAE (lower is
better). The $+$30 min horizon is shown for cross-task comparison; six-step overall
MAE is the primary T4 endpoint.}
\label{tab:routing}
\begin{tabular}{lcccc}
\hline
Strategy & T1 Macro-F1 & T2 Macro-F1 & T3 MAE (min) & T4 MAE (veh./5 min) \\
\hline
All-ML     & 0.6227 & 0.5617 & 36.506 & 44.697 \\
           & [0.5282, 0.7079] & [0.3133, 0.6549] & [23.540, 52.578] & [37.115, 53.274] \\
All-LLM    & 0.7070 & 0.8148 & 39.400 & 48.823 \\
           & [0.6255, 0.7803] & [0.5451, 0.9695] & [26.767, 55.034] & [41.490, 56.753] \\
ID-Routing & 0.7070 & 0.8148 & 36.678 & 43.656 \\
           & [0.6242, 0.7817] & [0.5444, 0.9698] & [23.383, 52.580] & [36.247, 52.293] \\
\hline
\end{tabular}
\par\smallskip\noindent{\footnotesize Entries show point estimates and scenario-bootstrap 95\% percentile
intervals (20,000 resamples). T2 is scored only on ground-truth collision scenarios; all
other tasks use 50 test scenarios. All-ML and ID-Routing share the same frozen
N-BEATSx predictor, input schema and six-horizon target at T4, so their downstream
contrast reflects upstream predictions rather than additional forecasting capacity.}
\end{table}

\section{Discussion}

The information density framework has a simple operational interpretation: across
tasks, evidence that provides more decision-relevant information per unit
representation cost coincides with a higher attainable level of performance,
whereas within a task the ceiling is set mainly by the task and the modality. The
word attainable is essential. Density constrains the upper frontier; it does not
predict the accuracy of every system. This interpretation is consistent with the
positive frontier slopes and the weak average association observed here.

The gain--cost decomposition gives the framework practical meaning. Modality design
is often framed as a search for inputs that add information, but comparable gains
can arrive at very different representational costs. Evidence efficiency may
therefore improve through fewer redundant tokens, a more compact evidence unit,
better task alignment or a shorter sufficient representation, rather than through
simply adding modalities. The density--performance map supplies the corresponding
diagnostic language: high-density but low-performing systems have evidence available
that is not being exploited; low-density but high-performing systems are plausible
domain models whose performance is supported by priors, training exposure or
specialized architecture; negative-density observations identify evidence that
actively degrades the decision.

The fusion experiment converts the density map from a diagnostic into a control
signal. Because the bias vanishes at zero strength, the architecture nests standard
cross-attention as a special case, so the observed gains reflect the density signal
rather than additional capacity. The gain averaged $+$0.54 percentage points across
the 45 paired runs and was largest exactly where the density map predicts
under-extraction --- tasks whose performance had not saturated ($+$3.23 points for
the CLIP encoder on DTD, individual runs up to $+$3.56), and negligible where
accuracy was already near the ceiling. This is consistent with the frontier
analysis: density measures an evidence resource that models do not automatically
exploit, and an explicit density signal helps to close part of this conversion gap.
The exploratory task-routing case study extends this logic from regions to tasks.
ID-Routing achieved the lowest overall test forecasting MAE among the three
strategies, but validation results and paired bootstrap intervals do not establish a
general advantage. Alignment and routing therefore operate at complementary levels:
alignment improves evidence use within a selected model, whereas routing selects
readers and propagation pathways across a multimodal chain.

Several limitations define the scope of the claim. Effective density is
model-relative and depends on the evidence partition, candidate set, probability
calibration and code-length estimator. The density-guided fusion experiment was
evaluated on general image-classification benchmarks; whether the same guidance
helps on the transportation tasks measured here remains untested. Estimates near
zero are sensitive to uncertainty, and the observational frontier does not by
itself establish causality. Two further limits follow from the measurement itself.
The numerator is estimated far less precisely than the denominator: the median 95\%
interval half-width is 0.074 bit for gain (quartiles 0.042--0.169; Appendix,
Table~A5), whereas the median relative half-width of the code-length estimate is
2.7\% (42.7\% for trajectories), and 57 of 172 gain intervals include zero, so part
of the apparent dominance of representation cost reflects differential precision.
The matrix contains 13 task clusters, which bounds the power of any cluster-level
interval. Broader domains, controlled interventions on representation cost,
automated density-threshold selection, untouched prospective evaluation and
inference-cost accounting are needed to determine how far the framework generalizes.

\section{Materials and Methods}

\subsection{Experimental design and data analysis}

We evaluated 13 transportation tasks spanning accident recognition, anomaly
detection, traffic-flow forecasting and risk assessment. The benchmark included
five evidence classes: text, images, LiDAR point clouds, vehicle trajectories and
structured records or time series. Each observation was associated with a scenario
identifier, a task question, a gold answer and the evidence available for that
scenario. The task question, answer instructions and non-evidence metadata formed a
frozen prompt scaffold. Evidence was supplied in a separate block so that it could
be masked or revealed without changing the task definition. The reference models
were evaluated with frozen weights; no model was fine-tuned on the evaluation
scenarios.

The scenario was the independent sampling unit. Evidence units from the same scene
share labels, context and acquisition conditions and were therefore never treated as
independent observations. All aggregation preserved this within-scenario dependence;
intervals were obtained by resampling the clustering unit declared for each analysis
--- cell (43 clusters) or task (13 clusters) --- and never individual evidence units.
The main analysis comprised 43 measured task--modality--model cells and 172 density
estimates across reference models and occlusion levels. Gemma was evaluated on the
NuScenes-QA image tasks.

Analyses were specified around four questions: why evidence types occupy different
density regimes; whether density organizes the upper boundary of chance-corrected
task performance; whether density estimated inside a multimodal model can serve as an
operational signal by biasing cross-attention towards high-density regions; and how
density can assist routing of tasks across language-model and machine-learning
readers. Dataset definitions, measured combinations, candidate-set sizes and model
coverage are listed in table A1; dataset-specific partitioning
parameters and encoder inventories are given in the Appendix.

\subsection{Tasks and answer representation}

Every task used a finite, adjudicable answer set $A=\{a_{1},\ldots,a_{K}\}$.
Classification tasks used their declared class labels directly. Quantitative tasks
were converted to candidate intervals at a resolution fixed before evaluation; the
candidate containing the annotated value was treated as the gold answer. Candidate
labels were designed to have distinguishable initial tokens. For each input state,
the model scores assigned to those tokens were extracted in one forward pass and
normalized over the candidate set. The same candidate strings, ordering and scoring
procedure were used for the masked and revealed states, so changes in probability
could be attributed to evidence rather than to a change in answer format.

Candidate-set size affects the accuracy expected from random choice and was therefore
retained as part of the task definition. We report chance-corrected accuracy as
\begin{equation}
\kappa=\frac{a-1/K}{1-1/K},
\label{eq:kappa}
\end{equation}
where $a$ is observed accuracy and $K$ is the number of candidates. Kappa equals zero
at chance and one at perfect accuracy, allowing tasks with different answer-space
sizes to be placed on a common performance axis. The candidate sets were frozen
before model evaluation and were not modified to improve a particular model's score.
Open-ended generation tasks were excluded because a unique probability for the
correct semantic answer cannot be recovered independently of wording.

\subsection{Evidence units and input representations}

Gain attribution and representation cost were defined on the same evidence units.
Units were chosen to remain semantically interpretable after masking and to match the
natural spatial or temporal scale of each modality. Text was partitioned into
coherent spans. Images were divided into fixed spatial regions, and visual sequences
into temporally ordered segments. LiDAR inputs were partitioned using the declared
spatial discretization. Trajectories were grouped by vehicle and time window, and
structured records or time series were divided into declared records or temporal
windows. Unit definitions and their ordering were fixed at the task level before
model evaluation. The cross-modal construction and ordering of these units are
summarized in fig. S1.

Each modality used a fixed representation appropriate to the reference model. Text
entered as native tokens. Images and video entered through the model's visual
interface. Trajectories were serialized with a frozen template that preserved vehicle
identity, time, position and the task-relevant motion fields available in the source
data. LiDAR and structured inputs used the discretization or serialization specified
for the task. Formatting tokens used only to delimit units were treated as part of
the prompt scaffold and were not counted as evidence content. Consequently, the
reported quantity concerns evidence as presented to a particular model, rather than a
model-independent property of the raw sensor stream.

The declared evidence-unit layout and incorporation order serve distinct purposes.
The incorporation order defines the cumulative sequence in which evidence is revealed
to the reference model and therefore the prefix used to allocate discriminative gain.
Code length is computed separately on the fixed complete-evidence layout. Changing
the incorporation order may redistribute gain among individual units, but changes
neither per-unit nor total code length; the complete-versus-absent endpoint gain also
remains unchanged. The principal analyses used the declared order; alternative orders
and partition resolutions were not evaluated. Scenarios in which a modality was
unavailable were excluded only from that modality's estimate.

\subsection{Occlusion and cumulative revelation}

For a modality containing $n$ ordered evidence units, we constructed a chain of
$n+1$ input states. The baseline state retained the frozen prompt scaffold but
replaced every evidence unit with an explicit missing annotation. State $i$ revealed
the first $i$ units and kept the remaining units masked; the final state contained
the complete modality evidence. The location and label of a masked unit were retained
so that masking did not shift later content or change the input structure. Text and
serialized inputs used a textual missing marker. Visual regions used structureless
blank content together with a missing-region indication. No mean filling, copied
observations or generative completion was used, because those procedures introduce
fabricated evidence rather than representing absence.

The main experiments used single-modality inputs: the prompt scaffold and one measured
modality were present, while the remaining modalities were absent. This construction
gives every modality the same no-evidence endpoint and permits direct comparison
without dependence on the order in which modalities are removed. It estimates the
information that the reference model can extract from a modality on its own, not the
conditional contribution of that modality when all other evidence is present.
Redundancy and synergy under joint inputs were considered separately and do not enter
the single-modality density estimates shown in the principal figures. Robustness
experiments evaluated masking ratios of 5\%, 10\%, 20\% and 30\% under identical task
definitions, candidate sets, representations and model settings.

\subsection{Discriminative gain}

Discriminative gain measures how revealing an evidence unit changes the model's
support for the gold answer. Let $s_{i}$ denote the input state after unit $i$ has
been revealed, $y$ the gold candidate and $p_{M}(y\mid s_{i})$ the normalized
probability assigned by reference model $M$. The signed gain of unit $i$ is defined
in bits as
\begin{equation}
g_{i}=\log_{2}p_{M}(y\mid s_{i})-\log_{2}p_{M}(y\mid s_{i-1}).
\label{eq:gain}
\end{equation}
Positive values indicate that the new evidence moves probability towards the correct
answer. A value near zero indicates negligible belief change, and a negative value
indicates interference. Negative gains were retained rather than truncated because
misleading evidence is substantively different from irrelevant evidence. The unit
gains telescope along the state chain: their sum equals the log-probability difference
between the complete-evidence and no-evidence endpoints. This identity provides a
direct consistency check on every scenario and avoids attributing more total gain than
is present in the endpoint comparison.

Candidate probabilities were bounded below by a fixed probability floor before taking
logarithms. The floor prevents unbounded gains when a model assigns numerical zero to
a candidate and was held constant across all conditions in the principal analysis.
Because gain is defined from a model's probabilities, it is model-relative and can be
affected by calibration. The analysis therefore interprets absolute density values
cautiously and emphasizes within-model comparisons, rank stability and signed regimes.

\subsection{Evidence code length}

Representation cost was estimated independently of the reference model using a
modality-appropriate encoding model $C$. For a tokenized evidence unit with content
tokens $z_{1},\ldots,z_{T}$ and fixed conditioning information $F$, its code length is
the autoregressive negative log-likelihood in bits:
\begin{equation}
\ell_{i}=-\sum_{t=1}^{T}\log_{2}p_{C}(z_{t}\mid z_{<t},F).
\label{eq:cost}
\end{equation}
Code length is small when the encoder predicts the evidence easily from its prefix and
conditioning information, and large when the representation is difficult to predict.
It therefore measures representational burden rather than file size or raw sensor
bandwidth. The encoding model was used only to score evidence and was not trained
jointly with the reference models. Keeping the encoding view fixed means that
comparisons among reference models vary through discriminative gain rather than
through a changing denominator.

Text code lengths were obtained from native token likelihoods. Visual evidence used
discrete visual tokens grouped according to the declared image regions or temporal
segments. The encoding model $C$ used throughout this study is Emu3
\cite{WangNextToken2026}, whose next-token-prediction interface provides token-level
conditional probabilities for both text and discrete visual tokens; LiDAR and
structured inputs are scored after their declared discretization or serialization into
token sequences. Serialized trajectories and structured records were scored over their
content tokens; separators, unit numbers and missing annotations were excluded from
the evidence cost. Where an evidence unit and an encoder token grid did not coincide
exactly, tokens were assigned deterministically to the unit containing their spatial
or temporal centre. Gain and code length were thus aligned to the same evidence unit
before aggregation; the full encoder selection and alignment rules are reported in the
Appendix.

\subsection{Effective information density and aggregation}

Within each scenario, signed gains and code lengths were first summed over the evidence
units included in the relevant condition. Scenario totals were then averaged within each
task--modality--model cell. Effective information density is defined as the ratio of
these expectations:
\begin{equation}
\rho=\frac{\mathbb{E}[G]}{\mathbb{E}[L]}.
\label{eq:rho}
\end{equation}
We used a ratio of expectations rather than the mean of unit-level ratios. The latter
can be dominated by units with extremely small denominators and gives equal weight to
scenarios carrying very different evidence budgets. The adopted estimator answers how
much signed discriminative gain is obtained per bit of evidence cost on average.
Positive density denotes supportive evidence per unit cost, values near zero denote
weak or redundant evidence, and negative density denotes evidence that is harmful on
balance. Confidence intervals were obtained by recomputing the complete ratio after
scenario-level resampling, rather than by propagating uncertainty from separately
fitted numerator and denominator models.

Density is conditional on the task, reference model, input representation, evidence
partition and encoding model. It should therefore not be interpreted as an intrinsic
ranking of modality types. A change in model or representation may alter how much
useful evidence is extracted even when the raw observation is unchanged. This
relativity is central to the intended use of the measure: it diagnoses whether a
specific system receives decision-relevant evidence efficiently and whether performance
limitations are more consistent with weak evidence, costly representation or
under-extraction by the model.

\subsection{Density-guided cross-attention}

The alignment experiment used a dual-encoder fusion architecture
\cite{LiAlignBeforeFuse2021}. A visual encoder divided each image into 64 regions and
produced a region feature by local pooling \cite{Anderson2018}; a text encoder mapped
the task prompt, comprising the question and the candidate answers, to a sentence
vector. A classifier head predicted a question-only posterior $p_{b}(y)$ over the
candidate set $Y$ from the sentence vector alone, and a region head predicted a class
posterior $p_{i}(y)$ for every region from the sentence vector and the region feature.
Region density is
\begin{equation}
\rho_{i}=\frac{D_{\mathrm{KL}}\!\left(p_{i}\,\|\,p_{b}\right)}{c_{i}},
\label{eq:region}
\end{equation}
where $D_{\mathrm{KL}}$ denotes the Kullback--Leibler divergence in bits and $c_{i}$ is
the number of visual tokens assigned to region $i$. The divergence is the expected
log-probability gain that observing the region provides about the answer and is
therefore the region-level analogue of discriminative gain; the token budget plays the
role of evidence code length. Region density entered the cross-attention
\cite{Vaswani2017} between the sentence query and the region keys as an additive logit
bias,
\begin{equation}
A_{i,k}=\mathrm{softmax}_{i}\!\left[S_{i,k}+\gamma\log\!\left(\frac{\rho_{i}+\varepsilon}{\sum_{j}\left(\rho_{j}+\varepsilon\right)}\right)\right],
\label{eq:attention}
\end{equation}
where $S_{i,k}$ is the unnormalized attention logit between region $i$ and query
position $k$, $\varepsilon$ is a small constant ensuring numerical stability and
$\gamma$ is a scalar controlling the strength of the density prior. The bias is
normalized across regions, so it reallocates attention towards evidence-efficient
regions without changing the total attention mass; at $\gamma=0$ the layer reduces
exactly to standard cross-attention. Training proceeded in two stages: the probe heads
were first fitted with the backbone frozen by minimizing the cross-entropy of $p_{b}$
and $p_{i}$ against the gold candidate, and the fusion layers were then trained on the
task loss with the density bias active.

Evaluation used five image-classification benchmarks (CIFAR-10 and CIFAR-100
\cite{Krizhevsky2009}, Flowers102 \cite{Nilsback2008}, OxfordPets \cite{Parkhi2012}
and DTD \cite{Cimpoi2014}) and three visual encoders (CLIP ViT-L/14
\cite{RadfordCLIP2021}, SigLIP2 Base \cite{TschannenSigLIP2_2025} and a combined
DINOv3 \cite{SimeoniDINOv3_2025}--CLIP encoder), with three random seeds per
dataset--encoder pair. The density-guided model was compared against the nested
$\gamma=0$ baseline, which shares the same backbone and training budget, so the
comparison isolates the contribution of the density bias. The bias strength $\gamma$
was selected for each dataset--encoder pair on a validation split from a frozen grid
(0, 0.03, 0.1, 0.3, 1, 3 and 10), and test performance was measured as balanced
accuracy. All comparisons were paired across seeds; significance was assessed with a
two-sided Wilcoxon signed-rank test over the 45 paired runs.

\subsection{Information density for task routing}

The case study used frozen PeMS incident scenarios with chronological train, validation
and test partitions. T1 mapped CHP Detail narratives to Collision, Traffic Hazard or
Other. T2 mapped the narratives to injury, no\_injury or unknown\_injury and was scored
only for ground-truth Collision scenarios; non-collision cases remained marked
not\_applicable rather than entering Macro-F1 as a fourth class. The ML readers for T1
and T2 were TF-IDF with linear support-vector classifiers \cite{Cortes1995,Pedregosa2011},
and the LLM reader was DeepSeek-V4.1-Flash \cite{DeepSeekV41Flash2026}. T3 used 48
structured roadway, time and traffic features together with strategy-specific upstream
predictions; its ML reader was CatBoost \cite{Prokhorenkova2018} and its LLM reader was
DeepSeek-V4.1-Flash. Validation and test inference used the predictions produced by the
corresponding strategy, not ground-truth upstream labels.

T4 predicted six non-cumulative flow values at $+$5, $+$10, $+$15, $+$20, $+$25 and
$+$30 min relative to the incident time $t_{0}$. Inputs were 12 primary-flow
observations at 5-min intervals from $t_{0}-60$ to $t_{0}-5$, together with the
strategy-specific incident-type, injury-status and duration outputs. All-ML and
ID-Routing used the same N-BEATSx \cite{Oreshkin2020,Olivares2023} artifact. All-LLM
generated the six values directly in a structured JSON response.

The primary classification metric was Macro-F1 and the primary regression metric was
MAE. T4 overall MAE was computed over all scenario--horizon absolute errors,
equivalently the mean of the 50 scenario-level six-step MAEs; the $+$30 min horizon
was additionally used for the cross-task summary table. No long-tail scenarios were
removed and predictions were not clipped or log-transformed. Ninety-five percent
percentile confidence intervals were computed by resampling scenarios with replacement
20,000 times using a fixed seed; classification intervals recomputed Macro-F1 within
each resample, including only ground-truth collision scenarios for T2; regression
intervals recomputed the mean scenario absolute error. Intervals for ID-Routing minus
baseline differences used the same resampled scenario indices within each paired
comparison. These intervals are descriptive and do not repair the model-selection
provenance.

The N-BEATSx architecture was selected without using the current test split. One
prompt-related provenance constraint qualifies the evaluation: this case study uses the
minimal-strict prompt variant, which was run after the formal results had been observed
and is therefore exploratory. Under the original prompt, All-LLM test overall T4 MAE
was 42.900 vehicles per 5 min, compared with 43.117 under the minimal-strict prompt;
ID-Routing was unchanged because it does not use the LLM at T4. The prompt comparison
is a sensitivity analysis, not an independent replication. The experiment compared
predictive metrics only and did not provide a complete accounting of tokens, latency,
energy or monetary cost across routes; accordingly, no computational-saving claim is
made, even though representation cost motivates the routing formulation.

\subsection{Performance-frontier analysis}

The central empirical hypothesis concerns attainable performance rather than the
conditional mean. We fitted upper-quantile regressions of chance-corrected accuracy on
signed information density at $\tau=0.90$, separately for the four masking ratios. The
0.90 quantile was selected to estimate the upper performance envelope while retaining
enough observations for stable estimation. Positive frontier slopes indicate that cells
with higher-density evidence support a higher upper level of performance. Observations
below the fitted frontier were retained: they represent systems that do not fully
convert the available evidence into task accuracy and are part of the interpretation
rather than regression outliers. Slopes are reported with both clustering levels (table A6), together with quantile sensitivity at $\tau=0.80$, 0.85, 0.90 and
0.95 and a leave-one-task-out refit.

To test whether the frontier reflects task difficulty rather than density, we estimated
a fixed-effects ladder: task intercepts, then task and modality intercepts, then the
full specification including the reference model (table A7). Within-task
mean trends are also reported (Fig.~\ref{fig:frontier}\textit{b}), but the within-task
slope is not used as evidence for or against a task-difficulty account, because a weak
within-task association is implied whenever the effect is predominantly between-task.
We did not interpret a positive frontier slope as evidence that increasing density
causally raises the accuracy of any individual model.

For visualization and regression, density values spanning positive and negative orders
of magnitude were represented on a sign-preserving logarithmic scale. All statistical
models were fitted on signed log density, with negative observations retained. The
density--performance plane was additionally divided into descriptive regimes using the
plotted reference thresholds; these regions support diagnosis of evidence-efficient,
under-extracted, prior- or domain-supported and interference-dominated cases, but the
thresholds are interpretive aids rather than learned decision rules.

\subsection{Uncertainty and reproducibility}

Uncertainty was estimated by resampling the declared clustering unit with replacement so
that all observations belonging to a selected cluster entered or left together. Density
intervals used scenario-level resampling and recomputed the complete ratio (1,000
resamples). For the frontier, cell- or task-level cluster resampling was performed on
the cell-level aggregates and the quantile regression was refitted (1,000 resamples; Appendix, Table~A6). Confidence intervals were obtained from the empirical resampling
distribution.

Robustness to masking strength was evaluated in four complementary ways: the
upper-frontier slopes across the four masking ratios, Spearman rank correlation between
densities at 5\% and 30\% occlusion ($r=0.940$), sign agreement (86.0\%), and a
leave-one-task-out refit in which each of the 13 tasks was removed in turn (13 of 13
positive; table A6). Rank agreement tests whether relative evidence
efficiency is preserved; sign agreement separately tests whether evidence remains
supportive or interfering. The six disagreements all had $|\rho|<10^{-4}$, so values
near zero were, as expected, the least stable.

All task definitions, candidate sets, prompts, segmentation rules and representation
templates were frozen before the corresponding model calls. Version identifiers, weight
hashes where recorded, inference settings and preprocessing configurations are given in
the release notes of the code repository. Deterministic preprocessing stages used fixed
random seeds, and intermediate gain and code-length records were retained so that
aggregate figures could be regenerated after data updates. No training was performed in
the primary measurement or frontier analyses. Statistical tests were two-sided where
applicable, and exact $P$ values, sample sizes and interval definitions are reported with
the corresponding results.




\section{Acknowledgments}
\paragraph*{Funding:}
This study is supported by the National Natural Science Foundation of China
(T2525020, 72631003).

\paragraph*{Author contributions:}
Z.Z. and Z.L. conceived and designed the study. Z.Z. developed the methodology and
software and performed the validation. S.L. curated the data. Z.Z. and S.L. wrote the
original draft. Y.S. performed the visualization and investigation. L.L. reviewed and
edited the manuscript. X.D. contributed to software development and validation. H.W.
contributed to the experiments. J.C. contributed to the conceptualization of the
methodology. Z.L. supervised the project.

\paragraph*{Competing interests:}
There are no competing interests to declare.

\paragraph*{Data, code and materials availability:}
The public release includes a synthetic example and the JSON schema used to
represent task scenes. The traffic-incident records and associated images analysed in
this study are not publicly redistributable because they were obtained under restricted
access; qualified researchers may request access from the data custodians, subject to
approval and applicable privacy and data-use requirements. The nuScenes-QA-mini
component \cite{QianNuScenesQA2024} is publicly available from Hugging Face
(\url{https://huggingface.co/datasets/KevinNotSmile/nuscenes-qa-mini}) under the CC
BY-NC-SA 4.0 licence and should be obtained directly from the original source. The code
repository provides instructions for reconstructing the local data layout and does not
redistribute restricted records, images or generated caches. The PeMS task-routing case
study used 332 Caltrans PeMS District 11 traffic-incident scenarios, divided
chronologically into 232 training, 50 validation and 50 test scenarios; the underlying
PeMS data are obtained from the California Department of Transportation through the
Caltrans PeMS platform \cite{CaltransPeMS}, and no restricted source records
are redistributed. Code required to reproduce the information-density calculations,
modality-specific occlusion procedures, image denominator measurements and result
aggregation is available at \url{https://github.com/Zhenz2020/Information_Density}. The
release contains the shared measurement library, reference runner, data schema, synthetic
example and a mock-scoring smoke test; model weights, tokenizer snapshots, inference
endpoints, credentials and restricted input data are not included.

\subsection{Supplementary materials}
Materials and Methods\\
Supplementary Text\\
Fig. A1\\
Tables S1 to S9\\
References \textit{(43-\arabic{enumiv})}

\appendix

\renewcommand{\thefigure}{A\arabic{figure}}
\renewcommand{\thetable}{A\arabic{table}}
\renewcommand{\theequation}{A\arabic{equation}}
\setcounter{figure}{0}
\setcounter{table}{0}
\setcounter{equation}{0}

\noindent This appendix reproduces the supplementary material of the journal
submission: the full measurement protocol (Appendix~A), supporting derivations and
design adjudications (Appendix~B), Fig.~A1 and Tables~A1--A9.

\section{Materials and Methods}

\subsection{Evaluation overview}

This framework evaluates the value of five classes of traffic evidence (textual
records, images, LiDAR point clouds, vehicle trajectories and structured records)
when admitted into the context of a multimodal large model. This model is frozen as
the reference model; a segment of evidence is occluded from the input, and the
change in the model's probability assigned to the correct answer is read and
converted to bits, yielding the discriminative gain of that evidence segment; the
negative log-likelihood (NLL) of that segment, likewise measured in bits, serves as
its evidence code length. At the modality level these quantities aggregate into
total gain and information density (the gain obtained per bit of code length). All
results are conditioned on the task and are jointly determined by (modality, input
representation, reference model); they hold relative to the chosen reference model,
which is a replaceable component. Modality rankings are compared within a single
model, and cross-model consistency is a pre-specified experimental finding.

The following subsections specify: the composition of tasks and scenarios; evidence
units and input representations; occlusion presentation; the readout of
discriminative gain; the computation of evidence code length; aggregate quantities
and joint measurements; theoretical guarantees; robustness and correctness checks;
the task-routing rules and exploratory PeMS case study; and the discipline of
statistical reporting and reproducibility. The design rationale for the provisions
of each subsection is given in Supplementary Note 4.

\subsection{Tasks, scenarios and answer representation}

The basic object of evaluation is the scenario: a complete cross-section of a
traffic event or a period of observation, consisting of an evidence sequence $x$
(composed of evidence units from each modality), scene metadata, and a label $y$.
Evidence is drawn from raw observations of five modality classes: textual records;
images; LiDAR point clouds; vehicle trajectories; and structured records or time
series. Scene metadata records information that varies with the scenario, such as
road type, observation conditions, and time and place.

Each evaluation assembles a scenario and a task into a prompt: the scene metadata,
the task question, and the answering requirements are collectively called the
frozen prompt scaffold $F$; the evidence forms a separate block that can be
occluded. Occlusion acts only on the evidence; $F$ is never modified. ``Context''
refers exclusively to everything that enters the model's input window and is never
conflated with $F$.

A task $t$ is defined by three elements: the question, the way the answer is
represented, and the scenario distribution. Labels come from dataset annotations or
physical ground truth and do not change during evaluation; scenarios are drawn
independently and identically distributed (i.i.d.) from the task's scenario
distribution. Evidence units within the same scenario share background and label
and do not constitute independent samples: the statistically independent unit is
the scenario, not the evidence unit; interval estimation and hypothesis testing
preserve this dependence: intervals are resampled over the clustering unit declared
for the analysis (cell or task), never over individual evidence units, and the unit
used is stated with every interval. A task must have an adjudicable gold label;
unlabeled tasks and open-ended generation tasks are out of scope (see Supplementary
Note 4.1.1 for the reasons for exclusion).

All tasks uniformly use candidate-set readout. The answer is written as a finite
candidate set $Y=\{y_{1},\ldots,y_{K}\}$; under the constrained answer template
specified by the answering requirements, the model outputs a single candidate; the
probabilities of the candidates' first tokens are read and normalized, yielding
$q_{M}(\cdot\mid s)$. Discrete discrimination tasks use their class sets directly.
Continuous-quantity tasks are binned at a declared resolution: the task definer
declares the output precision required for deployment or research (e.g., speed
binned in 1 m/s increments), the bins serve as the candidate set and are frozen
before evaluation; bin width cancels in gain differences, so resolution affects only
the approximation error. An answer with $K$ candidates conveys at most $\log_{2}K$
bits of task information (see ``Theoretical guarantees'' for the formal statement);
the candidates' first tokens must be mutually distinct and all probabilities must be
readable in a single forward pass; the resulting upper bound on answer information is
given in Supplementary Note 1.3. Tasks requiring higher resolution are outside the
applicable scope and default to the domain-model route (the physical, numerical, and
data-driven models already available in the transportation domain). This is a
boundary of applicability, not a prejudgment of evidence value.

\subsection{Evidence units and input representation}

Occlusion, code-length summation, and gain attribution are all performed on evidence
units: the unit is the minimal unit of these operations; its granularity determines
the resolution of attribution and is also the minimal selectable granularity for
context assembly. The processing pipeline of the five modality classes from raw
observation to model input is shown in Fig.~A1. Segmentation principle: units should
be self-contained and meaningful: after occluding one unit, the remaining input stays
readable and semantically intact. The segmentation rules and fixed ordering for each
modality are as follows.

The incorporation order and the encoding layout are distinct. The incorporation order
determines the cumulative states presented to the reference model and the prefix set
used to allocate gain to each unit. Code length is computed separately from the fixed
layout of the complete evidence. Changing the incorporation order therefore changes
the gain allocated to individual units but changes neither per-unit nor scenario-total
code length; the scenario-total endpoint gain is likewise invariant (see Supplementary
Note 1.4). The main results always use the declared order. The types of segmentation
rules belong to the method definition; numerical values such as grid density,
time-window length, and frames per segment are task-level frozen parameters, declared
and frozen per task before evaluation according to the spatiotemporal scale of the
phenomenon involved, with the basis of declaration kept on record and no adjustment
made after evaluation. The number of units varies naturally with the scenario; when a
modality is absent in a scenario, that scenario does not participate in the statistics
of that modality, and the measured coverage of each modality is reported in Table~A1.

Each modality enters the evaluation through a fixed input representation: text as its
native token sequence; images and video through a vision encoder; trajectories
converted to text via a serialization template frozen before evaluation. All results
are jointly determined by (modality, input representation, reference model): this paper
reports ``the information extractable by model $M$ from modality $m$ under
representation $r$ on task $t$,'' not an absolute attribute such as ``the information
content of a modality''; this setting aligns with the routing decision. The input
representation is a formal component of the evaluation framework and was declared and
frozen before evaluation.

Images enter the vision encoder as whole frames; frame resolution and resampling scale
are task-level frozen parameters; spatial blocks correspond to grid regions on the
resampled frame plane. Videos are sampled into frame sequences at a declared sampling
rate \textsuperscript{42}, and temporal segments are aligned with the processing
granularity of the vision encoder. The code length of visual evidence is computed under
a discrete visual-token view, because code length requires token-by-token conditional
probabilities over discrete tokens, whereas the vision encoder outputs continuous
features; the model selection and alignment rules for this encoding view are given in
``Evidence code length.''

The input representation of the trajectory modality is defined by the serialization
template \textsuperscript{43,44}. The template is organized by vehicle
group, aligned with the ``vehicle $\times$ time window'' units and ordering. The field
set (time, position, speed, and, when available, acceleration, etc.) belongs to the
evidence content and is declared by the task: removing a field is removing information,
not re-representing it. Numerical precision, delimiter style, and coordinate and time
references are representational degrees of freedom and constitute the format dimensions
of the template. Coordinates default to a shared scene-local reference (see
Supplementary Note 4.1.3 for the rationale). The default format was declared and frozen
at the task level.

A unit's code length accumulates only the negative log-likelihood of that unit's content
tokens; delimiters, numbering, and labels between units belong to the prompt template and
are not counted toward the evidence code length. The corresponding rule for visual
modalities is the visual-token groups of spatial blocks and temporal segments. Under
occlusion, a unit's content is replaced by a missing annotation, with its label and
position retained (see ``Occlusion presentation''). Serialization must not lose
task-relevant information, which is verified before evaluation by a three-layer check
(round-trip reconstruction, statistic preservation and event preservation; the
adjudication procedure is given in Supplementary Note 3.1). Any format that fails any
layer may not serve as the default format.

\subsection{Occlusion presentation}

Discriminative gain is obtained by subtracting the answer probabilities under two input
states, so it is necessary to define: what is the occluded evidence in the model's eyes?
The theoretically ideal reference is to marginalize the absent content over the data
distribution (averaging over all possible values of the absent unit), but this is
incomputable (see ``Theoretical guarantees'' for the information-theoretic meaning). The
default presentation is explicit missing annotation: the content of an occluded unit is
replaced in place by a missing annotation, the unit's label and position are retained,
and the rest of the input is untouched. For text and serialized trajectories the
annotation is itself text; for images and video, absence is expressed jointly by
structureless blank content and a paired textual annotation. All modalities share one
bottom line: no fabricated observational content may be injected into the input. The
annotation is a feasible approximation of marginalization.

Whether the filler content carries scene structure is the criterion for fabrication:
mean filling carries local statistics, copying the previous frame carries temporal
structure, and generative completion carries semantic structure; all three imitate
plausible observations and are uniformly prohibited. Structureless blank content (solid
color or regular patterns) is not included in this prohibition \textsuperscript{18,19}.
Deletion-based occlusion, which removes the occluded unit outright and shifts subsequent
content forward, likewise injects no fabricated content; it differs from explicit
annotation in whether the positional information that ``evidence once existed here'' is
retained. The consistency of conclusions under the two presentations serves as a
robustness check; the main results always use explicit annotation.

Modality-specific implementations: for text and serialized trajectories, the unit content
is replaced by a textual annotation with the label retained; for images, the occluded
spatial block is rendered as structureless blank and the missing region is indicated in
text, with position unchanged; for video, occluded segments are realized with annotation
frames. Whole-modality absence (all units of a modality occluded) is the endpoint state of
total gain, manifested as all units in that modality's region bearing annotations.

When measuring a modality, whether the remaining modalities are present must be stated.
This paper adopts single-modality input: each input = frozen prompt scaffold + evidence
from a single modality + answering requirements; the remaining modalities do not enter the
input. Total gain therefore measures the task information extractable from that modality
alone: the occlusion endpoint of every modality is the same no-evidence state, and
cross-modal comparison does not depend on measurement order. The cost is that it does not
directly answer ``how much is lost by occluding this modality when the remaining evidence
is present,'' a quantity that varies with the present content and is not additive; the
redundancy and synergy of multiple modalities present simultaneously are handled separately
by joint measurement.

Two uses of occlusion are distinguished throughout. The state chain described in
``Discriminative gain'' provides the primary measurement: cumulative prefix revelation with
per-unit attribution and endpoint totals. Separately, the robustness analysis evaluates
fixed masking ratios (5\%, 10\%, 20\% and 30\%; Table~A3): at each ratio, a random subset of
units of the declared proportion is masked under the same presentation rules, the density
quantities are recomputed, and the procedure is repeated $R$ times per scenario; reported
values at each ratio are averaged over repetitions, and rank and sign agreement across
ratios are reported in the main text.

\subsection{Discriminative gain}

For modality $m$ within a scenario, let its evidence units in the declared order be
$u_{1},\ldots,u_{n}$. Discriminative gain is read along a state chain: the chain contains
$n+1$ input states; state $i$ retains the first $i$ units and occludes the rest under the
default presentation, denoted $x_{m}^{(i)}$; $x_{m}^{(0)}$ is whole-modality absence and
$x_{m}^{(n)}$ is complete evidence. The input of each state = frozen prompt scaffold $F$ +
that state's modality-$m$ evidence + answering requirements. The chain starts from
whole-modality absence, incorporates units one by one in the declared order, and
terminates at complete evidence.

The discriminative gain of unit $i$ is the difference in the probability of the gold label
$y$ between two adjacent states:
\begin{equation}
g_{m,i}=\log_{2}q_{M}\!\left(y\mid x_{m}^{(i)},F\right)
-\log_{2}q_{M}\!\left(y\mid x_{m}^{(i-1)},F\right).
\label{eq:gsi}
\end{equation}
$g>0$ means incorporation raises the gold-label probability (supporting); $g<0$ means it
lowers that probability (misleading); the sign is a property of the model and evaluation
setup, not an objective property of the evidence. The gains sum term by term along the chain
and are identically equal to the difference in gold-label probability between the two
endpoints (complete evidence and whole-modality absence), i.e., the total gain of that
scenario; taking the expectation across scenarios yields the modality-level total gain. For
each unit we report both $g^{+}=\max(g,0)$ and $g^{-}=\max(-g,0)$: a negative gain is itself a
valid evaluation result, indicating that the evidence is pushing the model toward a wrong
answer. Attribution is defined relative to the declared order: changing the order changes the
allocation across units but not the endpoint difference; order shuffling serves as a
robustness check.

After normalization, a probability floor $p_{\min}$ is applied to the candidate
probabilities: candidate probabilities below the floor are raised to the floor and
renormalized. The floor gives candidate probabilities a uniform positive lower bound; the
absolute value of $g$ does not exceed a constant depending only on $p_{\min}$ and the number
of candidates (see ``Theoretical guarantees'' for the formal statement), and this
boundedness is a prerequisite for the sample-size derivation. $p_{\min}$ is a protocol
constant frozen before evaluation; its value is given in Table~A3.

Reading discriminative gain imposes three requirements on the reference model: it natively
accepts text, image, and video input \textsuperscript{4} (trajectories enter as text
after serialization); its interface returns token-level probabilities; and it can be
self-hosted and frozen, i.e., its weights, inference parameters, and prompt templates are
locked for the entire evaluation. Any model satisfying the three requirements may serve as
the reference model; the protocol is not bound to a specific selection, and protocol
constants do not change with the model. According to the interface's return capabilities,
models are used in three ways: open-source self-hosted models can support the full readout
of both discriminative gain and evidence code length; closed-source interfaces that return
only output-side token probabilities can support only the discriminative-gain readout, with
evidence code length still computed by an open-source self-hosted model; interfaces that
return no probabilities can only estimate answer probabilities by repeated sampling at a
fixed temperature, with the number of samples mandatorily reported and its error declared as
a limitation. The specific models, versions, and deployment configurations chosen for the
experiments in this paper are reported alongside the results
\textsuperscript{4,24} (model inventory released with the code
repository).

\subsection{Evidence code length}

An autoregressive model's probability of a token sequence decomposes by the chain rule: the
sequence probability equals the product of token-by-token conditional probabilities; taking
the negative base-2 logarithm, the code length of the sequence is the sum of the code lengths
of its tokens. This decomposition is also the principle of arithmetic coding: the sum of
token-by-token negative log-likelihoods is precisely the number of bits required to represent
the sequence with a practically realizable coding scheme; ``code length'' is therefore not a
metaphor \textsuperscript{16,45,46,47}.
Discriminative gain and evidence code length use the same probability readout, merely at
different positions (the answering position and the evidence position).

The evidence code length of unit $i$ is the negative log-likelihood of that unit's content
tokens under the encoding model $C$, conditioned on the same-modality prefix and the frozen
prompt scaffold:
\begin{equation}
\ell_{m,i}=-\sum_{t\,\in\,\text{unit }i}\log_{2}p_{C}\!\left(w_{t}\mid\text{preceding tokens},F\right).
\label{eq:lsi}
\end{equation}
The encoding model $C$ and the reference model $M$ occupy two distinct roles: $M$ reads the
discriminative gain and $C$ computes the evidence code length (see Supplementary Note 4.1.5
for the reasons for separation). Code length is computed on complete evidence: the state chain
alters the input only on the reference-model side, not on the encoding side; each (scenario,
modality) requires only one complete-evidence forward pass of the encoding model, from which
all unit code lengths are obtained at once and reused across all occlusion states.

Encoding models fall into two classes by input representation, with an additional encoding
variant for trajectories. Text and serialized trajectories share the text-class encoding
model: an autoregressive language model that returns input-side token-by-token conditional
probabilities and can be self-hosted and frozen; unit boundaries are guaranteed by template
delimiters and never straddle units after tokenization; the encoding input is the
concatenation of the frozen prompt scaffold and the complete evidence, with the answering
requirements placed after the evidence and not participating in the conditioning of code
length. Images and video use a discrete visual tokenizer: frames are converted to discrete
tokens that preserve spatial arrangement in the sequence (row-major order), so that spatial
blocks and temporal segments correspond to contiguous token groups. In the experiments
reported here, the text-class encoding model and the discrete visual tokenizer are both
instantiated by Emu3 \textsuperscript{4}, so all five modality classes are scored
within a single next-token-prediction framework.

Visual evidence exists in different forms in the two pipelines: what enters the reference
model is the reading view: frames become pixel input at the reference model's resampling
scale; what enters the encoding model is the encoding view: frames are converted to discrete
tokens at the tokenizer's processing granularity. Image units have no boundary markers as text
does, so ``which tokens belong to which block'' requires explicit assignment rules; the rules,
the alignment details and the declaration of inherent costs are given in Supplementary
Note 3.2. The code length of a spatial block is the sum of the code lengths of its assigned
tokens, referring to the same unit as the occluded pixel region in the reading view.

The number of forward passes per (scenario, modality) is $n+2$: the reference model completes
the entire state chain in $n+1$ passes, and the encoding model processes the complete evidence
once. A single forward pass per state simultaneously reads out the probabilities of all
candidates, so the number of candidates does not increase the number of forward passes; the
readout involves no sampling, and under the constrained answer template every readout yields a
valid distribution over the candidate set. The encoding model does not answer questions and may
be smaller than the reference model; its results are computed once and reused across all
occlusion states and all reference models. The cost of a full scenario is the sum over the
modalities present.

\subsection{Aggregate quantities and joint measurement}

Information density is a task-level quantity that cannot be read directly from a single
evaluation: a task defines a distribution over scenarios, and every concrete measurement takes
place on scenarios drawn from that distribution. Aggregation proceeds in two steps. Within a
scenario: the discriminative gains sum term by term along the state chain to give the scenario's
total gain; code lengths sum over units to give the scenario's total code length. Across
scenarios: taking expectations over scenarios yields the modality-level quantities:
\begin{equation}
G_{m}=\mathbb{E}\!\left[\sum_{i}g_{m,i}\right],\qquad
L_{m}=\mathbb{E}\!\left[\sum_{i}\ell_{m,i}\right].
\label{eq:GL}
\end{equation}
Information density is $\rho_{m}=G_{m}/L_{m}$, in units of bit/bit. $\rho_{m}$ is a ratio of
expectations, not an average of per-unit ratios: evidence with total code length $L_{m}$
produces gain $G_{m}$ on average, and $\rho_{m}$ directly answers ``how many bits of gain does
each bit of evidence produce''; the unit-level ratio $s_{i}=g_{i}/\ell_{i}$ is markedly
inflated when $\ell_{i}$ is small and is reported only as a unit-level diagnostic, not
participating in modality comparison or routing.

The budget curve $\Gamma_{m}$ characterizes how gain grows with the evidence budget
\textsuperscript{48}. Within a scenario, each state of the chain gives a point: the
cumulative code length and cumulative gain of the incorporated units, from the origin
(whole-modality absence) to the endpoint (complete evidence). For cross-scenario reporting,
for each declared budget value $B$ (in bits), each scenario incorporates units in the declared
order until the cumulative code length does not exceed $B$; the cumulative gain is read and the
expectation over scenarios is taken, giving $\Gamma_{m}(B)$. $\rho_{m}$ answers the linearized
question: a budget $B$ produces $\rho_{m}B$ gain on average; $\Gamma_{m}$ shows the actual
shape: whether gain is concentrated in the earlier or later portion, whether it saturates, and
whether there is a plateau.

Single-modality chains answer ``how much task information does each modality provide
independently''; redundancy and synergy at the combination level are answered by joint
endpoints. For a declared modality subset $S$:
\begin{equation}
G(S)=\mathbb{E}\!\left[\log_{2}q_{M}\!\left(y\mid\text{all modalities in }S\text{ complete},F\right)
-\log_{2}q_{M}\!\left(y\mid\text{all modalities in }S\text{ absent},F\right)\right].
\label{eq:GS}
\end{equation}
``Absent'' means all units in $S$ are replaced by missing annotations with labels retained; the
input is ``frozen prompt scaffold + the evidence of subset $S$ + answering requirements,'' with
modalities outside $S$ not entering, following the same rule as single-modality input. If $S$
contains a single modality, $G(S)$ is exactly the single-modality total gain $G_{m}$. Joint
measurement constructs no state chains for combined states and performs no per-unit
attribution; each declared subset requires only two forward passes (complete and absent).
Redundancy and synergy are read by comparing two quantities: if the sum of the per-modality
total gains $\sum_{m}G_{m}$ markedly exceeds $G(\text{all})$, the modalities' information
overlaps substantially; if $G(\text{all})$ exceeds $\sum_{m}G_{m}$, the evidence is
complementary. The implications of the two cases for routing are given in ``Prospective task
routing and downstream validation.''

\subsection{Theoretical guarantees}

This subsection states the five guarantees on which the protocol relies; their statements and
implications are as follows, with proofs and derivations given in Supplementary Note 1.
(1) \textit{Ideal limit}: if the reference model produces the true conditional distribution and
annotated absence is equivalent to marginalization, the expectation of the discriminative gain
along the state chain equals the conditional mutual information; this is the answer to ``what is
being measured.'' (2) \textit{Bias decomposition}: the difference between $G_{m}$ and the
conditional mutual information equals the difference in expected log-loss between the complete
and absent states (the log-losses of the two states are denoted $L_{1}$ and $L_{0}$; the portion
exceeding the minimum achievable under the true conditional distribution is the excess
log-loss); the bias has a determinate form and is not uncontrollable noise; $L_{0}$ and $L_{1}$
are reported separately, and the equality of their difference with $G_{m}$ constitutes a
self-consistency check. (3) \textit{Answer-side upper bound}: under candidate-set readout, an
answer conveys at most $\log_{2}K$ bits. (4) \textit{Incorporation-order invariance}: changing
the incorporation order changes only the per-unit allocation; the scenario total gain and code
length are unchanged; this explains why the declared ordering does not alter scenario totals.
(5) \textit{Boundedness}: the probability floor bounds $|g_{m,i}|$ and the scenario total gain by
a constant depending only on $p_{\min}$ and the number of candidates; this is a prerequisite for
the sample-size derivation.

\subsection{Robustness and correctness checks}

Robustness was evaluated using the four occlusion ratios, cross-model agreement,
leave-one-task-out refitting and quantile sensitivity (Supplementary Note 5). The
constructed-scenario tests and calibration check were not performed and are not treated as
completed validation.

Constructed-scenario tests with known structure would provide an additional check of the
measurement pipeline because the expected measurement results can be computed in advance. Four
prospective constructions --- duplicated redundancy, irrelevant evidence, complementary synergy
and misleading evidence --- were pre-specified. These tests were not performed in the present
study; pipeline correctness therefore rests on the internal consistency checks that accompany
every scenario (gain additivity plus the endpoint identity in Supplementary Note 1.2), and no
constructed-scenario acceptance is claimed.

The trustworthiness of the read probabilities would be assessed by a calibration check: the
model's probabilities assigned to the candidates are compared against the labels, binned by
claimed probability, and the within-bin empirical frequencies are plotted against the claimed
probabilities (a reliability diagram). This check was not executed in the present study. Poor
calibration would not exclude results --- ranking conclusions may still hold --- but it would
require the interpretation of absolute density values to be weakened, which is one reason the
present analysis leans on signed regimes and within-model comparisons.

The dependence of conclusions on the choice of reference model was examined by the pre-specified
generality check and is reported in Supplementary Note 5.1 (Table~A4). Rankings agree closely on
the serialized modalities but not on the only image cells measured with a second model, so
cross-model agreement is claimed for the serialized modalities only.

\subsection{Task routing and downstream validation}

Routing converts measured total gain, density and joint endpoints into modeling recommendations
at two levels. The first level selects the modeling paradigm --- LLM-centric, domain-model or
hybrid --- using the declared output range first and measured extractability second; the second
level assembles the context within the LLM-centric route according to the joint endpoints,
choosing parallel assembly when synergy is significant, a principal-modality backbone when one
modality dominates, and de-redundified assembly otherwise. The criteria and their design
rationale are given in Supplementary Note 4.1.6. The present study additionally includes an
exploratory downstream case study of a fixed allocation informed by the task-level density
estimates in Fig.~2\textit{a} of the main text, using a PeMS incident chain (Supplementary
Note 6). This case study evaluates task-level assignment across heterogeneous predictors; it
does not fit or validate an automated router, re-estimate task densities at deployment time, or
search routing thresholds. The general routing rules therefore remain prospective, and no
general downstream performance advantage is claimed.

\subsection{Statistics and reproducibility}

The scenario is the statistically independent unit of measurement, and evidence units within a
scenario are never treated as independent observations. Two clustering levels are reported for
every interval, because the observations available for analysis are cell-level aggregates
nested in tasks: cell-level resampling (43 clusters) and task-level resampling (13 clusters).
For the performance frontier the task-level interval is the conservative one and is reported as
primary, with the cell-level interval alongside it (Table~A6). Modality differences are computed
scenario by scenario on the same scenarios and resampled in the same way. Multiple comparisons
across dataset--encoder pairs and across task--modality cells, when performed, are designated
for correction with the Holm step-down procedure. The analyses reported in the present study
each test a single pre-specified hypothesis, so no multiplicity correction was applied and no
corrected values are reported.

Sample size is determined in three steps: from boundedness (guarantee 5) the range of gain
values is obtained, and a concentration inequality for bounded quantities yields a conservative
planning size; after a pilot (a small-scale preliminary evaluation) measures the scenario-level
variance, the inequality incorporating the measured variance reduces it; the target precision
$\varepsilon$ and confidence level $\alpha$ are declared before evaluation. Formulas and
numerical values are given in Supplementary Note 2.2 and Table~A3, and the precision actually
achieved is reported in Supplementary Note 5.2 (Table~A5).

Results are accompanied by the protocol tables cited, the achieved interval widths (Table~A5)
and the clustering level used for each interval. Model versions, weight hashes and inference
parameters are released with the code repository; where a deployment did not record a hash, the
model name and release date are given instead and the omission is flagged in the release notes.
Scenario counts per cell are not reported; only cell-level aggregates are retained.

Implementation details of the inference engine affect the probability readout: prefix caching
(an engine feature that reuses prompt-prefix computation for speed) must be disabled, because
when enabled the input-side probabilities depend on request order; random seeds are fixed. All
code, templates, protocol tables, and declared values are released together with the paper.

\section{Supplementary Text}

\subsection{Statements and proofs of the theoretical guarantees}

The ``Theoretical guarantees'' subsection of the Supplementary Methods states the five
guarantees on which the protocol relies; this note gives their complete statements and proofs.
Notation follows the main text: task $t$, scenario, frozen prompt scaffold $F$, candidate set
$Y$ ($|Y|=K$), gold label $y$, reference model $M$, evidence code-length encoding model $C$,
unit gain $g_{i}$, scenario total gain and modality-level total gain $G_{m}$, probability floor
$p_{\min}$. $\mathbb{E}$ denotes expectation over the task's scenario distribution; within each
guarantee the modality $m$ is fixed and the subscript on unit indices is omitted. Throughout
this Supplementary Information, $q_{M}$ and $w_{t}$ correspond to $p_{M}$ and $z_{t}$ in the
main text.

\subsubsection{Ideal limit}

\textit{Proposition.} If the conditional distribution given by the reference model coincides
with the true conditional distribution of the data, and annotated absence is distributionally
equivalent to marginalization over the absent units, then along the state chain
\begin{equation}
\mathbb{E}\!\left[g_{m,i}\right]=I\!\left(U_{m,i};Y\mid U_{m,1},\ldots,U_{m,i-1},F\right),
\label{eq:n11}
\end{equation}
and the expectation of the scenario total gain equals $I(X_{m};Y\mid F)$.

\textit{Proof.} Under the conditions of the proposition, $q_{M}(\cdot\mid x^{(i)})$ is the true
conditional distribution $p(\cdot\mid U_{1}\ldots U_{i},F)$ (the absent part has been
marginalized, so the conditioning depends only on the present units). Hence
\begin{equation}
\begin{aligned}
\mathbb{E}\!\left[g_{m,i}\right]
&=\mathbb{E}\!\left[\log_{2}p\!\left(y\mid U_{1}\ldots U_{i},F\right)
-\log_{2}p\!\left(y\mid U_{1}\ldots U_{i-1},F\right)\right]\\
&=\mathbb{E}\!\left[\log_{2}\frac{p\!\left(y\mid U_{1}\ldots U_{i},F\right)}
{p\!\left(y\mid U_{1}\ldots U_{i-1},F\right)}\right]
=I\!\left(U_{i};Y\mid U_{1}\ldots U_{i-1},F\right),
\end{aligned}
\label{eq:n12}
\end{equation}
where the per-scenario difference is the log-likelihood ratio between the two distributions,
whose expectation is the KL divergence; the final expression is given by the chain rule of
mutual information. $D_{\mathrm{KL}}$ denotes the KL divergence (relative entropy; in bits when
the base is 2). Summing over $i$ along the chain, the chain decomposition of mutual information
gives exactly
\begin{equation}
\sum_{i}I\!\left(U_{i};Y\mid U_{1}\ldots U_{i-1},F\right)
=I\!\left(U_{1},\ldots,U_{n};Y\mid F\right)=I(X_{m};Y\mid F),
\label{eq:n13}
\end{equation}
i.e., the expectation of the scenario total gain equals the conditional mutual information
between the modality's complete evidence and the answer given the frozen prompt scaffold. Q.E.D.

\textit{Implication.} Discriminative gain is the counterpart of conditional mutual information
under this protocol's operational occlusion: the two coincide when all ideal conditions are
satisfied; when they are not, the deviation is characterized by the next guarantee.

\subsubsection{Bias decomposition}

\textit{Proposition.} Let $L_{1}=\mathbb{E}[-\log_{2}q_{M}(y\mid X_{m},F)]$ and
$L_{0}=\mathbb{E}[-\log_{2}q_{M}(y\mid F)]$. Then $G_{m}=L_{0}-L_{1}$, and
\begin{equation}
G_{m}-I\!\left(X_{m};Y\mid F\right)
=\left[L_{0}-H(Y\mid F)\right]-\left[L_{1}-H\!\left(Y\mid X_{m},F\right)\right],
\label{eq:n14}
\end{equation}
where $H$ is the conditional entropy; each bracket is the excess log-loss of the corresponding
input state, i.e., the amount by which it exceeds the minimum expected log-loss achievable by
answering with the true conditional distribution.

\textit{Proof.} First equality: $G_{m}$ is the expectation of the scenario total gain; by
telescoping along the chain, each scenario's total gain equals $\log_{2}q_{M}(y\mid X_{m},F)
-\log_{2}q_{M}(y\mid F)$, and taking the expectation gives $G_{m}=L_{0}-L_{1}$.

Second equality: from the equivalent characterization of conditional mutual information
$I(X_{m};Y\mid F)=H(Y\mid F)-H(Y\mid X_{m},F)$, adding and subtracting on both sides gives
\begin{equation}
\begin{aligned}
G_{m}-I\!\left(X_{m};Y\mid F\right)
&=\left(L_{0}-L_{1}\right)-\left(H(Y\mid F)-H\!\left(Y\mid X_{m},F\right)\right)\\
&=\left[L_{0}-H(Y\mid F)\right]-\left[L_{1}-H\!\left(Y\mid X_{m},F\right)\right].
\end{aligned}
\label{eq:n15}
\end{equation}
In each bracket, the first term is the model's expected log-loss in that state and the second is
the optimal expected log-loss under the true conditional distribution (the conditional entropy);
their difference is the excess log-loss, equivalent to the KL divergence between the model
distribution and the true distribution in that state, $D_{\mathrm{KL}}(p\|q_{M})\geq 0$, which is
always non-negative. Q.E.D.

\textit{Implication.} The measurement bias is not uncontrollable noise but the difference in
excess log-loss between the two input states. The experiments report $L_{0}$ and $L_{1}$
separately: their difference being equal to $G_{m}$ constitutes an implementation-level
self-consistency check.

\subsubsection{Answer-side upper bound}

\textit{Proposition.} Under candidate-set readout, the answer takes values among $K$ candidates,
and any readout conveys answer information bounded above by $\log_{2}K$ bits.

\textit{Proof.} The entropy of any distribution over the candidate set is at most $\log_{2}K$
(with equality for the uniform distribution); the mutual information between the gold label and
any answering distribution does not exceed the smaller of the two entropies, hence does not
exceed $\log_{2}K$. This bound applies to the answer-side information content, not to a realised
log-score gain: a unit gain is a difference of two gold-label log-probabilities and can exceed
$\log_{2}K$ when the probability floor is active. The absolute bound on a realised gain is
instead $C(p_{\min},K)$ from Supplementary Note 1.5, which constrains its magnitude rather than
its information content. Q.E.D.

\textit{Implication.} This upper bound is a deployment property of the declared resolution (see
``Tasks, scenarios and answer representation''), not an artifact of the evaluation pipeline; when
a task requires higher resolution, a finer candidate set should be declared.

\subsubsection{Incorporation-order invariance}

\textit{Proposition.} With the evidence layout fixed, changing the incorporation order changes
only the intermediate states of the chain: the scenario total gain is invariant, the gain
allocated to each unit changes with the order, and the code length is unaffected by the
incorporation order.

\textit{Proof.} The scenario total gain $=\log_{2}q_{M}(y\mid X_{m},F)-\log_{2}q_{M}(y\mid F)$.
The two endpoints are respectively the inputs with complete evidence and with whole-modality
absence, uniquely determined by the evidence layout and independent of the incorporation order; a
term-by-term sum is independent of summation order, so the total gain is invariant. Each unit's
allocation $g_{i}$ depends on the prefix set $\{U_{1},\ldots,U_{i-1}\}$; changing the order
changes the prefix and hence the allocation. Code length is computed by the chain decomposition on
the fixed layout of the complete evidence (see ``Evidence code length''); with the layout
unchanged, the code length is unchanged. Q.E.D.

\textit{Implication.} Scenario total gain is invariant to incorporation order by construction,
although per-unit allocations may change.

\subsubsection{Boundedness}

\textit{Proposition.} The probability floor $p_{\min}$ gives every candidate's probability a
uniform positive lower bound; neither $|g_{m,i}|$ nor the absolute value of the scenario total
gain exceeds
\begin{equation}
C\!\left(p_{\min},K\right)=\log_{2}\!\left(\frac{1+(K-1)p_{\min}}{p_{\min}}\right),
\label{eq:n16}
\end{equation}
and this bound does not grow with the number of units $n$.

\textit{Proof.} After applying the floor and renormalizing:
$\tilde{q}(k)=\max(q(k),p_{\min})/Z_{+}$, where the normalization factor
$Z_{+}=\sum_{k}\max(q(k),p_{\min})$. From $Z_{+}\geq 1$ and $Z_{+}\leq 1+(K-1)p_{\min}$ we get
\begin{equation}
\frac{p_{\min}}{Z_{+}}\leq\tilde{q}(k)\leq 1,
\label{eq:n17}
\end{equation}
i.e., in any state, the probability of any candidate (including the gold label) lies in
$[p_{\min}/Z_{+},\,1]$. The unit gain is the difference of the base-2 logarithms of the gold-label
probability at two adjacent states, so
$|g_{i}|\leq\log_{2}(Z_{+}/p_{\min})=C(p_{\min},K)$. The scenario total gain telescopes along the
chain to the difference of the base-2 logarithms of the gold-label probability at the two
endpoints, each of which lies in $[p_{\min}/Z_{+},1]$, so $|G|\leq C(p_{\min},K)$; the same bound
as for the unit gain, not growing with $n$. This is exactly the property required by the
sample-size derivation (Supplementary Note 2.2): the gain is a uniformly bounded quantity, to
which Hoeffding's inequality applies directly. Q.E.D.

\subsection{Probability floor, sample size, and statistical correction}

\subsubsection{Constraints on the value of the probability floor}

At most $K-1$ candidates are raised by $p_{\min}$ (the normalization sum is identically 1, so at
least one candidate is not raised), hence any $p_{\min}\leq 1/K$ is feasible; in practice one
takes $p_{\min}\ll 1/K$, so that the normalization factor $Z_{+}=1+(K-1)p_{\min}\approx 1$ and the
bound $C(p_{\min},K)\approx\log_{2}(1/p_{\min})$. The default value of $p_{\min}$ is given in
Table~A3. The protocol semantics of the floor: when the model's confidence in a candidate falls
below the floor, the protocol no longer distinguishes ``very low'' from ``even lower.''

\subsubsection{The three steps of sample-size determination}

\textit{Step 1 (planning).} By Supplementary Note 1.5, the scenario total gain is a uniformly
bounded quantity taking values in $[-C,C]$ (interval length $2C$). For target precision
$\varepsilon$ and confidence level $\delta$, Hoeffding's inequality gives the conservative
planning sample size
\begin{equation}
n_{0}=\frac{2C^{2}\log(2/\delta)}{\varepsilon^{2}}.
\label{eq:n21}
\end{equation}

\textit{Step 2 (reduction).} After a pilot (a small-scale preliminary evaluation) measures the
scenario-level variance $\hat{\sigma}^{2}$, Bernstein's inequality gives
\begin{equation}
n_{1}=\frac{2\left(\hat{\sigma}^{2}+C\varepsilon/3\right)\log(2/\delta)}{\varepsilon^{2}},
\label{eq:n22}
\end{equation}
which is markedly smaller than $n_{0}$ when $\hat{\sigma}^{2}\ll C^{2}$.

\textit{Step 3 (declaration).} The target precision $\varepsilon$ and confidence level $\alpha$
are declared before evaluation; default values are given in Table~A3. The planning figure is a
conservative requirement rather than a description of what was achieved; the precision actually
obtained is reported in Supplementary Note 5.2 (Table~A5).

\subsubsection{Multiple-comparison correction}

\textit{Family-wise error rate (Holm step-down procedure).} Sort the $p$-values of the $m$
modality differences in ascending order $p_{(1)}\leq\cdots\leq p_{(m)}$; the threshold for the
$j$-th decision is $\alpha/(m-j+1)$; compare one by one starting from $p_{(1)}$, stopping at the
first non-rejection, rejecting all hypotheses before that point. Compared with Bonferroni
(uniform threshold $\alpha/m$), this achieves higher average power while maintaining family-wise
error-rate control.

\textit{Simultaneous confidence band for budget curves (max-$t$ bootstrap; prospective
protocol --- no budget-curve estimates are reported in the present study).} For each bootstrap
sample $b$, compute the maximum absolute deviation over the entire curve
$M_{b}=\max_{B}|\hat{\Gamma}^{(b)}(B)-\hat{\Gamma}(B)|$; take the empirical $(1-\alpha)$ quantile
$q_{1-\alpha}$ of $\{M_{b}\}$; the confidence band $\hat{\Gamma}(B)\pm q_{1-\alpha}$ holds
simultaneously for all $B$. Pointwise intervals do not have curve-level coverage, hence the
maximum-based correction is required.

\subsection{Operational details}

\subsubsection{Serialization and fidelity details}

\textit{Field set.} The field set of the serialization template is declared by the task and
registered in Table~A2. Default fields: time $t$, position $(x,y)$, speed $v$; kinematic
quantities such as acceleration $a$ are appended when available. The field set belongs to the
evidence content: removing a field is removing information, not re-representing it.

\textit{Adjudication procedure of the three-layer self-check.} First, round-trip reconstruction:
the serialized text is parsed back into a numerical sequence according to the template grammar
and compared point by point with the original trajectory; coordinate and speed errors must not
exceed the declared quantization step (default step 0.01 in the serialized numeric units).
Second, statistic preservation: task-relevant statistics are computed separately from the
original and parsed values, and the differences should fall within the magnitude of quantization
error; the inventory of statistics (mean speed, maximum deceleration, line-crossing time, etc.)
is declared per task in the released task manifest. Third, event preservation: the key events on
which the answer depends (line crossing, hard braking, lane change, etc.) must be recoverable
from the serialized text by simple rules. Any format that fails any layer may not serve as the
default format.

\subsubsection{Visual encoding and block-assignment details}

\textit{Selection requirements for the discrete visual tokenizer.} A model that converts images
and video to discrete tokens must satisfy: tokens preserve spatial arrangement in the sequence
(row-major order), so that spatial blocks and temporal segments correspond to contiguous token
groups; and its processing granularity is aligned with the segment length declared by the task.
The discrete visual tokenizer used in the experiments is Emu3 \textsuperscript{4}; the
selection inventory is reported with the model inventory released with the code repository.

\textit{Alignment rules between the encoding and reading views.} Text units have explicit
delimiters between them, and no model's tokenization will cut a unit in half; images have no such
boundary markers: the block grid declared by the task and the tokenizer's token grid are two
different partitions whose boundaries need not coincide, so ``which tokens belong to which
block'' requires explicit rules. There are two rules: block boundaries are declared in frame-plane
normalized coordinates, independent of resolution, and both sides share the same block definition;
and in the encoding view each token is assigned to the block containing its spatial center;
cross-boundary tokens are assigned by center, deterministically and without ties.

\textit{Declaration of inherent costs.} The pixels covered by the same block in the reading view
and the encoding view differ slightly owing to different resampling scales; this is an inherent
cost of using two models and is declared together with the alignment rules. The two pipelines do
not interfere with each other during evaluation: the encoding model always processes the complete
evidence, and occlusion occurs only on the reference-model side; the alignment rules are merely
the grouping basis for code-length summation and add no forward passes.

\subsection{Design adjudications and remarks}

\subsubsection{Design adjudications}

\textbf{4.1.1 Tasks and answer representation.}

\textit{Exclusion of open-ended generation tasks.} The correct answer to an open-ended generation
task has no unique string representation, and the readout of gold-label probability is overly
sensitive to wording: two phrasings of the same task yield different ``correct-answer
probabilities,'' so discriminative gain cannot be defined.

\textit{Candidate-set readout unifies continuous and discrete tasks.} Discrete tasks naturally
have class sets; after continuous tasks are binned at the declared resolution, bin width cancels
in gain differences and resolution affects only the approximation error. The two task classes
therefore share the same readout, the same statistics, and the same routing criteria, with no need
for a separate likelihood readout for continuous quantities. The mathematical argument for
binning: the difference in the probability of the bin containing the gold value equals the
difference of log-densities at the gold value under a piecewise-uniform approximation, and the bin
width cancels in the difference.

\textbf{4.1.2 Evidence-unit segmentation.}

\textit{The trade-off in unit granularity.} Units should be self-contained and meaningful: after
occluding one unit, the remaining input stays readable and semantically intact, undistorted by
dangling references. The granularity at which ``which segment of evidence is at work'' is answered
is exactly the unit. Overly coarse segmentation leaves attribution without an object: with the
whole frame as a single unit, the contributions of the signal-light region and the conflict-point
region cannot be distinguished. Overly fine segmentation makes occlusion create breaks in syntax
and reference, degrading attribution into noise.

\textit{Images: rejecting whole frames and bounding boxes.} Whole-frame units make within-frame
attribution impossible. Segmentation by bounding boxes introduces an additional detection model,
and the segmentation result then varies with that model's output, no longer belonging to a
freezable method definition. A fixed grid holds for arbitrary scenarios, and under row-major order
each block corresponds to a contiguous group in the visual-token sequence, so block-level code
length has a definite assignment.

\textit{Trajectories by ``vehicle--time window.''} What attribution must answer is precisely
``which vehicle's motion during which period changed the judgment''; segmenting by vehicle
separates the two dimensions of ``who'' and ``when''; if one instead slices the whole scene by
time, occluding one slice removes the motion of all vehicles at once, confounding the two
dimensions. The serialization template is organized by vehicle group, aligned with this. Example
of task-level granularity declaration: an intersection-conflict task takes time windows on the
order of seconds matching the interaction duration; highway tasks may take longer windows.

\textbf{4.1.3 Input representation.}

\textit{Coordinates default to a shared scene-local reference.} Zeroing coordinates per vehicle
would destroy the relative geometry among vehicles, which is precisely the criterion for
conflict-type tasks.

\textit{No ``absolute version'' of information density.} All results are jointly determined by
(modality, input representation, reference model); what is reported is ``the information
extractable by the model from the modality under the representation on the task''; changing the
model or the representation changes the conclusions \textsuperscript{49}, so there is no
model-independent ``information content of a modality.'' Model-relativity is not a defect but a
property aligned with routing decisions \textsuperscript{21,50}.

\textit{Ratio of expectations, not expectation of ratios.} First, budget semantics: evidence with
a given total code length produces the total gain on average, and density directly answers ``how
many bits of gain does each bit of evidence produce.'' Second, numerical stability: unit-level
ratios are markedly inflated when the code length is small, and their average does not equal the
ratio of expectations; unit ratios serve only as diagnostics.

\textbf{4.1.4 Occlusion presentation.}

\textit{The stratified basis of explicit missing annotation.} For text and serialized trajectories
the annotation is itself text; natural language abounds in expressions of absence, and models are
no stranger to such expressions from pre-training; for images and video, absence is expressed
jointly by two components: the occluded region is rendered as structureless blank, and the missing
semantics are carried by a paired textual annotation; vision-language models read input in exactly
this image--text coexistence \textsuperscript{13,51}.

\textit{The prohibition on fabricated filling.} Mean filling carries local statistics, copying
the previous frame carries temporal structure, and generative completion carries semantic
structure; what the three measure is the model's reaction to fake data
\textsuperscript{52,53}, not to the absence of evidence, so all are prohibited.

\textbf{4.1.5 Discriminative gain and evidence code length.}

\textit{Prefix-style state chain.} The alternative is grid-style occlusion (each unit occluded
independently with the rest complete). The prefix style obtains a per-unit decomposition with
$n+1$ readouts, and the terms sum identically to the endpoint difference; the grid style has no
such additivity, and when multiple units are occluded, interactions among the occluded regions
make attribution uninterpretable. The cost (attribution depends on the declared order) is bounded
by the order-invariance property of scenario totals (Note 1.4).

\textit{Positive/negative decomposition.} Reporting only the positive part would record both
``misleading'' and ``irrelevant'' as zero, leaving the two indistinguishable; a negative gain is
itself a valid evaluation result, indicating that the evidence is pushing the model toward a wrong
answer.

\textit{Separation of the encoding model and the reference model.} First, cross-model comparison
has a single source of variation: when the reference model is replaced, the code length is
unchanged, so changes in information density come entirely from the discriminative gain. Second,
for visual evidence there is no choice: the reference model's vision encoder outputs continuous
features and cannot give token probabilities, so code length must be computed by a discrete visual
tokenizer; the separation lets the five modality classes share the same structure. Third, the
encoding is computed once and shared by all reference models. The cost: gain holds relative to the
reference model and code length relative to the encoding model.

\textit{Probability floor.} The floor provides a uniform positive lower bound on candidate
probabilities, making the gain uniformly bounded (Note 1.5), a prerequisite for the sample-size
derivation; without the floor, unit gains are unbounded where probabilities approach zero, and no
finite sample size can guarantee estimation precision.

\textbf{4.1.6 Aggregation and routing.}

\textit{Cross-scenario alignment of budget curves (prospective protocol --- not evaluated in the
present study).} For each declared budget value, each scenario incorporates units in the declared
order until the cumulative code length does not exceed that value; the cumulative gain is read and
the expectation is taken, so the curve is defined on the budget axis rather than the scenario axis
and is comparable across scenarios. The derived ``code-length ascending'' curve has been removed:
unit-level selection belongs to the territory of alignment-method papers; this paper routes at the
modality level.

\textit{No state chains for joint endpoints.} The length of a combined state chain grows
exponentially with the number of modalities, and per-unit attribution at the combination level
answers no decision need; routing requires only two directional signals (redundancy and synergy),
which are read out with two forward passes (complete and absent).

\textit{The principal modality is selected regardless of modality type.} If the principal modality
is trajectories with high total gain, this precisely shows that the reference model can extract
information from serialized trajectories, and the LLM-centric route holds; prejudging by
``trajectories $\rightarrow$ domain model'' would substitute modality type for measurement itself,
contradicting the entire design of this framework.

\textit{Triggering of the hybrid route.} Significant synergy indicates that the reference model
itself can extract the joint information, arguing for parallel assembly within the LLM-centric
route rather than the hybrid route. The hybrid trigger is: the task contains an output component
exceeding the expressive precision of the candidate set (a fact declared by the task) + some
modality with significantly positive total gain exists for the measurable part of the answer
(measured). Output precision is a task specification, not a prejudgment of evidence value.

\textit{Downstream validation with a lightweight fusion head.} Within the region-level fusion
experiment, this is the only stage that involves training: the feature-extraction part is frozen
and only the fusion layer is trained; what is tested is the incremental effect of density-guided
fusion with frozen feature extractors, rather than end-to-end task routing; the training budget is
small and comparable. The separate PeMS case study uses task-specific trained predictors and is
documented in Supplementary Note 6; it is not covered by this lightweight-fusion training
statement.

\subsubsection{Limitations and remarks}

\textit{The relationship between calibration and the form of bias.} The entire evaluation rests on
the answer probabilities given by the model; if the model is overconfident (e.g., claiming 0.8
while being correct only 60\% of the time), the trustworthiness of the absolute values of gain is
impaired. The calibration check (``Robustness and correctness checks'') is the empirical diagnosis
of the bias decomposition of Note 1.2: the bias decomposition gives the theoretical form of the
bias, and the calibration check gives its empirical behavior on the evaluation scenarios.

\textit{Boundary of the trajectory representation.} The trajectory conclusions of this paper are
limited to the serialized representation; the code length and gain of the native numerical route
may be higher, left for future verification with time-series foundation models; this boundary does
not affect routing decisions (the object of routing is precisely ``trajectories in the serialized
representation'').

\textit{Retirement of numerical-string likelihood.} An early version read the answers of
continuous tasks via the likelihood of digit-by-digit numerical strings; it was retired for being
sensitive to format encoding and not equivalent to candidate-set readout; the reasons are recorded
here to prevent its re-proposal during review.

\textit{Where CRPS/MAE belong.} The continuous ranked probability score (CRPS) and mean absolute
error (MAE) do not enter the gain readout; they are assigned to the evaluation metrics of the
downstream-validation layer.

\begin{table}[htbp]
\centering
\caption*{\textbf{Table A2.} Task protocol fields. This table defines the fields recorded for
each task. The measured task-level values are listed in Table~A1 and in the released task
manifest.}
\small
\begin{tabular}{@{}>{\raggedright\arraybackslash}p{3.2cm}
>{\raggedright\arraybackslash}p{7.4cm}
>{\raggedright\arraybackslash}p{3.4cm}@{}}
\toprule
Field & Definition & Source\\
\midrule
Task identifier & Task name and label source (dataset annotation or physical ground truth) & Task definition\\
Question and candidate set & Task question, candidate labels $Y$, candidate count $K$ and, for quantitative tasks, fixed bin boundaries & Task definition\\
Scenario distribution & Dataset, number of eligible scenarios and per-modality scenario coverage & Data manifest\\
Segmentation parameters & Unit type, grid density, time-window length, frames per segment and rationale for the declared scale & Task-level declaration\\
Serialization fields & Field set, default format and default-format identifier & Task-level declaration\\
Sampling parameters & Video sampling rate, image resampling scale and point-cloud sampling rule & Task-level declaration\\
Occlusion parameters & Occlusion ratios, repetition count and masking presentation & Protocol constants and run manifest\\
\bottomrule
\end{tabular}
\end{table}

\begin{table}[htbp]
\centering
\caption*{\textbf{Table A3.} Protocol constants. Framework-level constants are declared once and
frozen for the primary analysis.}
\small
\begin{tabular}{@{}>{\raggedright\arraybackslash}p{3.6cm}
>{\raggedright\arraybackslash}p{8.0cm}
>{\raggedright\arraybackslash}p{2.4cm}@{}}
\toprule
Constant & Meaning & Default value\\
\midrule
Probability floor $p_{\min}$ & Minimum candidate probability before normalization and log operations & 1e-4\\
Occlusion ratios & Primary masking grid used for robustness analysis & 0.05, 0.10, 0.20, 0.30\\
Occlusion repetitions $R$ & Random masking repetitions per scenario and occlusion ratio & 20\\
Bootstrap replicates $B$ & Scenario-level percentile bootstrap replicates & 1,000\\
Confidence level $\alpha$ & Two-sided interval and Holm correction level & 0.05\\
Sample-size target & Planning precision and confidence for scenario-level gain & $\varepsilon=0.2$ bit; $\alpha=0.05$\\
\bottomrule
\end{tabular}
\end{table}

\subsection{Statistical results}

This note reports the statistical results that the preceding protocol sections specify but do not
evaluate. All values are computed from the cell-level aggregate table produced by the measurement
pipeline (43 cells, 172 density estimates); only cell-level aggregates are retained for release.
Coefficients are quantile-regression slopes at $\tau=0.90$ unless stated otherwise. Intervals are
percentile bootstrap intervals over 1,000 resamples of the stated clustering unit with a fixed
seed; this resampling operates on regression fits rather than on the pipeline's own gain
estimates, and is therefore distinct from the scenario-level bootstrap of $B=1,000$ replicates
declared in Table~A3.

\subsubsection{Cross-model agreement}

The generality check pre-specified in the protocol was executed on the 48 observations in which
Qwen3-VL-8B and Mistral NeMo were both measured. Density rankings agree closely across the two
models overall, and within trajectories and structured records, but much less within text; the
heterogeneity is reported as-is rather than averaged away. The only image cells measured with a
second model (Gemma, three cells at four occlusion levels) do not reproduce the Qwen ordering, so
cross-model agreement is claimed for the serialized modalities only.

\begin{table}[htbp]
\centering
\caption*{\textbf{Table A4.} Cross-model agreement of density rankings.}
\small
\begin{tabular}{@{}>{\raggedright\arraybackslash}p{4.6cm}
>{\raggedleft\arraybackslash}p{2.2cm}
>{\raggedleft\arraybackslash}p{1.6cm}
>{\raggedleft\arraybackslash}p{1.8cm}
>{\raggedleft\arraybackslash}p{1.8cm}@{}}
\toprule
Comparison & Matched obs. & Spearman $\rho$ & $P$ & Sign agreement\\
\midrule
Qwen3-VL-8B vs Mistral NeMo & 48 & $+$0.790 & $2.5\times10^{-11}$ & 93.8\%\\
\quad Trajectory $+$0.872; structured $+$0.524; text $+$0.247 & & & & \\
Qwen3-VL-8B vs Gemma & 12 & $-$0.056 & 0.86 & 75.0\%\\
\quad Image $-$0.056 (three cells $\times$ four levels) & & & & \\
\bottomrule
\end{tabular}
\tabnote{Matched on task, modality and occlusion level. Sign agreement is the fraction of
matched observations assigned the same density sign by both reference models. The Gemma
comparison rests on a single task family and is reported for completeness only.}
\end{table}

\subsubsection{Achieved precision}

Precision is reported as achieved rather than planned, because the declared requirement
($\varepsilon=0.2$ bit, Table~A3) was not used as a prospective stopping rule or to adjust the
realized sample sizes. Across cell--occlusion estimates, the median half-width of the 95\%
interval on gain is 0.074 bit and three quarters meet the declared target; on cost, the median
relative half-width is 2.7\%, except for trajectories, where it is 42.7\%. A third of the gain
intervals include zero: these are near-zero estimates for which the sign of density cannot be
resolved and which are most sensitive to the masking level.

\begin{table}[htbp]
\centering
\caption*{\textbf{Table A5.} Precision achieved across cell--occlusion estimates.}
\small
\begin{tabular}{@{}>{\raggedright\arraybackslash}p{4.4cm}
>{\raggedright\arraybackslash}p{3.4cm}
>{\raggedright\arraybackslash}p{5.8cm}@{}}
\toprule
Quantity & Value & Note\\
\midrule
Half-width of 95\% CI on $G$, median & 0.074 bit & quartiles 0.042--0.169; 95th percentile 0.659\\
Estimates within the declared target & 129/172 (75.0\%) & $\varepsilon=0.2$ bit, Table~A3\\
Estimates whose $G$ interval includes zero & 57/172 (33.1\%) & near-zero density; sign unresolved\\
Relative half-width of 95\% CI on $L$, median & 2.7\% & image 2.1\%, LiDAR 0.8\%, text 3.6\%, structured 0.1\%, trajectory 42.7\%\\
Half-width of 95\% CI on $L$, median & 112.5 bit & absolute scale of the denominator\\
\bottomrule
\end{tabular}
\end{table}

\subsubsection{Performance frontier}

Upper-quantile regression of chance-corrected accuracy on signed log density gives a positive
slope at every occlusion level, and the slope is stable across quantiles and to dropping any
single task. The interval is consistent across clustering levels: task-level and cell-level
resampling both exclude zero at every occlusion level. Adding fixed effects locates the frontier
between tasks: with task intercepts the slope falls from 8.1 to 0.5 percentage points per decade
($P=0.13$), whereas with task and modality intercepts it remains positive ($+$3.6 percentage
points, $P<0.001$), indicating a within-cell component alongside the dominant cross-task
ordering. The within-task mean slope is positive ($+$4.4 to $+$5.3 percentage points) but
concentrated in the incident-impact-assessment task (excluding it: $+$0.6 to $+$1.4), so the
frontier is read as primarily a cross-task ordering rather than a within-task gradient.

\begin{table}[htbp]
\centering
\caption*{\textbf{Table A6.} Frontier slopes and their clustering-level intervals.}
\small
\setlength{\tabcolsep}{3.6pt}
\begin{tabular}{@{}lcccccc@{}}
\toprule
Occlusion & $n$ & Slope (pp/decade) & Pseudo $R^{2}$ & Task CI & Cell CI & LOTO range\\
\midrule
5\%  & 43 & $+$8.07 & 0.350 & [$+$3.0, $+$9.7] & [$+$4.5, $+$9.4] & 6.1 to 8.1\\
10\% & 43 & $+$8.44 & 0.341 & [$+$3.0, $+$9.0] & [$+$3.8, $+$9.5] & 5.9 to 8.8\\
20\% & 43 & $+$9.62 & 0.303 & [$+$2.3, $+$10.2] & [$+$3.6, $+$10.2] & 6.6 to 9.8\\
30\% & 43 & $+$9.53 & 0.319 & [$+$2.2, $+$10.0] & [$+$4.3, $+$10.3] & 7.0 to 9.5\\
\bottomrule
\end{tabular}
\tabnote{Slopes are quantile-regression coefficients at $\tau=0.90$, in percentage
points of chance-corrected accuracy per decade of signed log density. Task CI and Cell
CI are 95\% percentile bootstrap intervals from task-level (13 clusters) and cell-level
(43 clusters) resampling; LOTO is the leave-one-task-out refit. Leave-one-task-out
ranges are the minimum and maximum slope obtained when each of the 13 tasks is removed
in turn; none is negative. Quantile sensitivity at $\tau=0.80$, 0.85, 0.90 and 0.95
remains positive at every occlusion level (5.7 to 9.6 percentage points).}
\end{table}

\begin{table}[htbp]
\centering
\caption*{\textbf{Table A7.} Density slope under fixed effects.}
\small
\begin{tabular}{@{}>{\raggedright\arraybackslash}p{7.2cm}
>{\raggedleft\arraybackslash}p{2.6cm}
>{\raggedleft\arraybackslash}p{1.6cm}
>{\raggedleft\arraybackslash}p{1.8cm}@{}}
\toprule
Fixed effects (172 observations, $\tau=0.90$) & Slope (pp per decade) & $P$ & Pseudo $R^{2}$\\
\midrule
none & $+$8.07 & $<$0.001 & 0.321\\
task & $+$0.46 & 0.125 & 0.706\\
task $+$ modality & $+$3.56 & $<$0.001 & 0.730\\
task $+$ modality $+$ model & $+$2.83 & $<$0.001 & 0.743\\
modality $+$ model (no task) & $+$5.55 & $<$0.001 & 0.550\\
\bottomrule
\end{tabular}
\tabnote{Occlusion-level indicators are included in every specification. Task intercepts attenuate
the slope to statistical insignificance, showing that the frontier is carried primarily by
between-task variation; the positive slope remaining under task and modality intercepts indicates
an additional within-cell component, which the within-cell mean analysis ($+$1.3 percentage points,
$P=0.07$) suggests is modest and estimator-sensitive.}
\end{table}

\subsubsection{Variance decomposition and predictive power}

Representation cost dominates the dispersion of density: the variance of $\log$ cost is 2.5 times
that of $\log$ gain, and $\log$ cost alone accounts for 0.78 of the variance of $\log$ density.
This dominance must be read alongside the precision asymmetry in Table~A5, since the numerator is
measured far less precisely than the denominator. Predictive power is weak for every
single-variable proxy: in five-fold cross-validation grouped by task, density is the best of the
five, 0.26 above gain alone, and cost alone predicts in the wrong direction. Density should
therefore not be presented as a point predictor, which is consistent with the frontier result in
5.3.

\begin{table}[htbp]
\centering
\caption*{\textbf{Table A8.} Variance decomposition and cross-validated predictive power.}
\small
\begin{tabular}{@{}>{\raggedright\arraybackslash}p{7.6cm}
>{\raggedright\arraybackslash}p{6.0cm}@{}}
\toprule
Quantity & Value\\
\midrule
$\operatorname{Var}(\log_{10}|G|)$ / $\operatorname{Var}(\log_{10}L)$ / $\operatorname{Var}(\log_{10}|\rho|)$ & 0.40 / 1.00 / 1.70\\
$R^{2}$ of $\log|\rho|$ explained by $\log L$ alone & 0.775\\
Held-out Spearman, density $\rho$ & $+$0.48\\
Held-out Spearman, gain $G$ & $+$0.22\\
Held-out Spearman, cost $-\log L$ & $-$0.18\\
Held-out Spearman, modality baseline & $-$0.14\\
Held-out Spearman, task $\times$ occlusion mean & $-$0.47\\
\bottomrule
\end{tabular}
\tabnote{Held-out Spearman correlations are computed in five-fold cross-validation grouped by task
(seed 20260824): each fold holds out whole tasks, a univariate linear calibration of
chance-corrected accuracy on the candidate variable is fitted on the training folds, and the
Spearman correlation between the pooled held-out predictions and the observed accuracy is
reported. Density and gain enter on the signed-log scale (reference $10^{-6}$) and cost as
$-\log_{10}L$; baselines are training-fold group means, with the task $\times$ occlusion baseline
evaluated at the occlusion level because held-out tasks are unseen. Values are
definition-sensitive: without the per-fold calibration, gain ranks slightly above density
($+$0.61 versus $+$0.59).}
\end{table}

\subsection{Exploratory information-density-assisted task routing with PeMS}

\subsubsection{Study design and task allocation}

The PeMS case study used a frozen set of 332 Caltrans PeMS District 11 traffic-incident scenarios,
divided chronologically into 232 training, 50 validation and 50 test scenarios. The task graph
comprised incident-type classification (T1), observable injury-status classification (T2),
incident-duration regression (T3) and six-step traffic-flow forecasting (T4), connected as
T1 $\parallel$ T2 $\rightarrow$ T3 $\rightarrow$ T4. Three allocations were compared: All-ML used
conventional machine-learning predictors throughout; All-LLM used DeepSeek-V4.1-Flash
\textsuperscript{38} throughout; and ID-Routing used the fixed assignment
LLM $\rightarrow$ LLM $\rightarrow$ ML $\rightarrow$ ML. The allocation was informed by the
task-level density estimates in Fig.~2\textit{a} of the main text and frozen; no online router was
trained.

T1 mapped CHP Detail narratives to Collision, Traffic Hazard or Other. T2 mapped the narratives to
injury, no\_injury or unknown\_injury and was scored only for ground-truth Collision scenarios;
non-collision cases remained not\_applicable. The ML readers for T1 and T2 were TF-IDF with linear
support-vector classifiers. T3 used 48 structured roadway, time and traffic features together with
strategy-specific upstream predictions; its ML reader was CatBoost. T4 used 12 primary-flow
observations (where $t_{0}$ denotes the incident time) from $t_{0}-60$ to $t_{0}-5$ and
strategy-specific T1--T3 outputs to predict non-cumulative flow at $+$5, $+$10, $+$15, $+$20,
$+$25 and $+$30 min. All-ML and ID-Routing shared the same frozen N-BEATSx artifact, input schema
and six-horizon target; All-LLM generated the six values directly. Validation and test inference
used strategy-specific upstream predictions rather than ground-truth labels.

\subsubsection{Metrics, uncertainty and overall forecasting results}

Classification was evaluated by Macro-F1 and regression by MAE. T4 overall MAE was computed over
all scenario--horizon absolute errors, equivalently the mean of the 50 scenario-level six-step
MAEs for validation or test. No long-tail scenarios were removed, and predictions were not clipped
or log-transformed. Confidence intervals were scenario-bootstrap 95\% percentile intervals based
on 20,000 resamples with replacement and a fixed seed. Classification intervals recomputed
Macro-F1 within each resample; regression intervals recomputed mean scenario absolute error.
Paired strategy differences used the same resampled scenario indices. These intervals are
descriptive and do not repair model-selection provenance.

\begin{table}[htbp]
\centering
\caption*{\textbf{Table A9.} Overall six-step PeMS traffic-flow forecasting MAE by split and
strategy.}
\small
\begin{tabular}{@{}llc@{}}
\toprule
Split & Strategy & Overall T4 MAE (vehicles per 5 min)\\
\midrule
Validation & All-ML & 43.204\\
Validation & All-LLM & 48.419\\
Validation & ID-Routing & 43.253\\
Test & All-ML & 41.852\\
Test & All-LLM & 43.117\\
Test & ID-Routing & 41.335\\
\bottomrule
\end{tabular}
\end{table}

ID-Routing gave the most favourable test point estimate for overall T4 MAE, but the validation
split was marginally worse than All-ML. On test data, the ID-Routing reductions relative to All-ML
and All-LLM were 0.518 vehicles (1.24\%) and 1.782 vehicles (4.14\%), respectively. Exploratory
paired-bootstrap 95\% intervals for the ID-Routing minus baseline overall-MAE differences were
$-1.94$ to 0.44 against All-ML and $-5.17$ to 1.95 against All-LLM; both include zero. ID-Routing
gave the lowest MAE at five of the six forecast horizons, with All-LLM lower only at $+$15 min.
The case study therefore supports a coherent routing pattern rather than a uniform or statistically
resolved performance advantage.

\subsubsection{Provenance and scope}

The N-BEATSx architecture was selected without using the current test split. One prompt-related
provenance constraint qualifies the evaluation: the case study uses the minimal-strict prompt
variant, which was run after the formal results had been observed and is therefore exploratory.
Under the original prompt, All-LLM test overall T4 MAE was 42.900 vehicles per 5 min, compared with
43.117 under minimal-strict; ID-Routing was unchanged because it does not use the LLM at T4. This
prompt comparison is a sensitivity analysis, not an independent replication.

T2 was evaluated only on ground-truth collision scenarios in both splits, and its small class
support warrants caution, particularly for rare injury categories. The supplied package contains
frozen predictions, model artifacts and recomputation code, but not the raw dataset required to
retrain the complete pipeline or the threshold-search record needed to validate an automated
router. Task-level density estimates are reported in Fig.~2\textit{a} of the main text. The
experiment compared predictive metrics only and did not provide complete token, latency, energy or
monetary-cost accounting; no computational-saving claim is made. Prospective work should estimate
reader-specific densities on training and validation data, freeze the allocation rule before test
evaluation, and report task performance together with end-to-end inference cost.

\section{Fig. A1}

\begin{figure}[htbp]
\centering
\includegraphics[width=\textwidth]{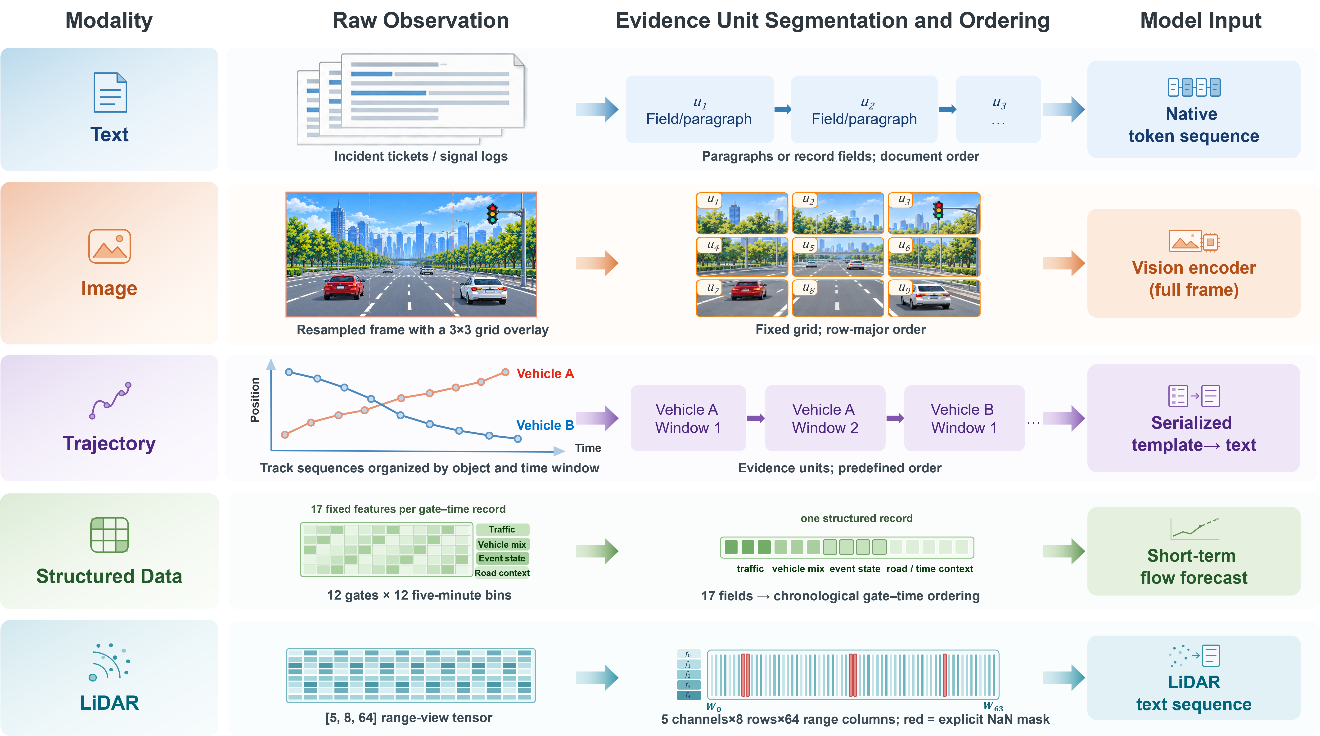}
\caption*{\textbf{Figure S1.} Construction of evidence units across modalities. Raw text, image,
trajectory, structured-data and LiDAR observations are partitioned into ordered evidence units
before conversion to model input: text into coherent spans, images into fixed spatial regions,
visual sequences into temporal segments, LiDAR into declared spatial cells, trajectories into
vehicle-by-time-window groups and structured records into declared records or windows. The same
unit boundaries define cumulative occlusion, gain attribution and code-length aggregation, so that
discriminative gain and representation cost always refer to the same piece of evidence. Grid sizes,
temporal windows and ordering rules were frozen at the task level before evaluation; formatting
tokens used only to delimit units are treated as part of the prompt scaffold and are not counted as
evidence content.}
\label{fig:units_si}
\end{figure}

\end{document}